\documentclass[letterpaper]{article}

\usepackage[preprint]{aaai2027}
\usepackage[hyphens]{url}
\usepackage{graphicx}
\usepackage{natbib}
\usepackage{caption}
\usepackage{amsmath,amssymb,amsthm}
\usepackage{mathtools}
\usepackage{array}
\usepackage{booktabs}
\usepackage{enumitem}
\usepackage{tikz}
\usepackage{subcaption}

\newcommand{\R}{\mathbb{R}}

\newcommand{\SHAP}{\mathrm{SHAP}}
\newcommand{\Bz}{\mathrm{Bz}}

\newtheorem{theorem}{Theorem}
\newtheorem{proposition}[theorem]{Proposition}
\newtheorem{corollary}[theorem]{Corollary}
\newtheorem{lemma}[theorem]{Lemma}
\theoremstyle{definition}

\newtheorem{example}[theorem]{Example}
\theoremstyle{remark}

\title{A Spectral Theory of Explanations:\\Connecting SHAP Values with Formal Explanations\\[0.5em] (Full Version with Technical Appendix)}
\author{
    Marcelo Arenas\textsuperscript{\rm 1},
    Ricardo Rodriguez-Reveco\textsuperscript{\rm 2},
    Mar\'ia Alejandra Schild\textsuperscript{\rm 1}
}
\affiliations{
    \textsuperscript{\rm 1}Pontificia Universidad Cat\'olica de Chile \& IMFD Chile\\
    \textsuperscript{\rm 2}Ruhr University Bochum, Germany
}

\begin{document}
\maketitle

\begin{abstract}
Recent work has derived a closed-form expression for SHAP values in terms of the Walsh–Hadamard representation of Boolean functions. Motivated by this connection, we develop a unified spectral framework for comparing explanation notions defined in fundamentally different ways, including SHAP values, abductive explanations, and formal feature irrelevance. We represent Boolean classifiers as sign functions and use their Fourier expansions to express these notions in a common language; throughout, SHAP denotes interventional SHAP under a uniform background distribution. This reveals that their disagreement arises from different ways of combining the same spectral terms: SHAP reweights interactions by their order, whereas irrelevance is governed by exact cancellations. The framework yields bounds on the SHAP value of an irrelevant feature, with dimension-free guarantees for decision trees and majority-vote tree ensembles. We further show that several attribution indices used in practice are linear functionals of the Fourier coefficients. This motivates the question of whether one can define a linear index whose score vanishes exactly for irrelevant features. We prove that this is impossible in general. Finally, we move beyond linearity and construct a polynomial index that does vanish exactly for irrelevant features.
\end{abstract}

\section{Introduction}\label{sec:introduction}

Machine-learning models increasingly support decisions for which a
prediction must be inspected, justified, or contested. In such
settings, predictive accuracy alone is insufficient when the reasons
behind an output remain opaque. Explainable AI (XAI) addresses this
problem by developing methods that make model behavior accessible to
users and developers, a need that is particularly acute in
high-stakes applications~\cite{guidotti2018survey,miller2019explanation,rudin2019stop}.

SHAP is among the most prominent approaches to local feature
attribution~\cite{ribeiro2016lime,lundberglee2017,covert2021removing}.
It assigns each feature a numerical score obtained by averaging its
marginal contribution over partially specified
instances~\cite{shapley1953value,sundararajan2020many}. This quantitative view is useful for decomposing a prediction into feature-level contributions that can then be ranked. Formal XAI takes a different approach. Abductive
explanations identify subset-minimal sets of observed feature values
that are sufficient to force the prediction, and formal feature
relevance records whether a feature occurs in at least one such
explanation~\cite{ignatiev2019,darwiche2020reasons,barcelo2020complexity,marquessilvaignatiev2022}. These notions provide
a logical guarantee about the prediction rather than an average
contribution.

The two perspectives need not agree. A formally irrelevant feature
may receive a nonzero SHAP value and may even receive a larger
magnitude than relevant features~\cite{huang2024failings}. This
mismatch does not mean that either notion is necessarily incorrectly defined:
they answer different questions. It does, however, make their
relationship difficult to analyze and cautions against interpreting
an attribution score as a certificate of formal relevance. A common mathematical language is needed to compare these notions, understand why they differ, and bound their disagreement through the structure of the classifier.

We develop such a language using the Walsh--Hadamard representation of
Boolean functions. Our contribution is not new transform machinery,
but a spectral framework for explanation. Building on the SHAP formula
of \citet{gorji2025neurips}, we represent a classifier as a sign
function and associate each spectral coefficient with its signed
contribution at the instance being explained. Conditional prediction
values, SHAP scores, weak abductive explanations, and formal
irrelevance can then all be expressed using the same coefficients.
This exposes the source of the mismatch: irrelevance is governed by
exact cancellations, whereas SHAP reweights the terms according to
the sizes of their index sets.

The framework makes it possible to bound the gap. We derive a bound on the SHAP value of an irrelevant feature that is controlled by the spectral levels that can contribute, and specialize it to decision trees and majority-vote tree ensembles. More broadly, the representation covers several other attribution methods. This allows us to ask whether a different linear weighting could recover formal relevance exactly. We prove that no linear spectral index can do so in general. We then use the coefficients to construct a polynomial index that succeeds. This construction is a proof of concept rather than a definitive attribution method: it demonstrates that the framework is general enough both to compare existing notions and to define new indices whose scores vanish exactly for irrelevant features.

\paragraph{Practical implications.}
For users of SHAP, the tree bound is an interpretation guarantee: a
SHAP magnitude above the bound certifies formal relevance, whereas a magnitude
at or below it is inconclusive. On trained trees and forests,
irrelevant features often outrank relevant ones
(Section~\ref{sec:certificate-empirical}), so formal explanations
remain the appropriate tool when relevance must be guaranteed. For
attribution research, the impossibility result shows that no linear
reweighting of the spectrum detects relevance exactly, for any
semivalue and any background distribution.

\paragraph{Scope.}
We work with Boolean classifiers and with interventional SHAP under a
uniform background distribution, the setting in which abductive
explanations and formal feature relevance are standard. The Fourier
analysis and the SHAP formula hold for every real-valued function on
$\{-1,1\}^n$, but the characterizations of weak AXps and of
irrelevance use that the classifier is sign-valued. Extending them to
real-valued predictors, multi-class classifiers, and probabilistic
circuits~\cite{vergari2021compositional} is left for future work.

\paragraph{Contributions.}
The following are our main contributions:
\begin{itemize}
\item We introduce a unified spectral framework for local explanation
and obtain spectral characterizations of weak AXps and formal feature
irrelevance alongside the existing spectral formula for SHAP.
\item We identify reweighting of exact cancellations as the mechanism
behind the mismatch and bound the SHAP value of an irrelevant feature,
with dimension-free guarantees for decision trees and majority-vote
tree ensembles, a relevance certificate that uses the SHAP value
alone, and an empirical study on trained models.
\item We show that Banzhaf, semivalues, WeightedSHAP, and
matching-score feature importance are linear spectral indices, and
prove that no index in this general class vanishes exactly for
irrelevant features when $n\geq2$.
\item We construct a uniform polynomial relevancy index as a proof of
concept showing that the signed spectral coefficients can support
exact agreement with formal feature relevance, and we discuss its
interpretation and its computation.
\end{itemize}

Appendix~\ref{app:proofs} contains the proofs, including the results
on computing PRI in Appendix~\ref{app:computing-pri}.
Appendix~\ref{app:empirical} presents the full empirical study.
Appendix~\ref{app:product-backgrounds} treats product backgrounds.

\section{Preliminaries}\label{sec:prelim}

We fix the two explanation notions and encodings used throughout. We
first define abductive explanations and uniform-background interventional SHAP for
Boolean classifiers, and then translate them to the sign
representation used in the spectral analysis.

\subsection{Boolean classifiers and formal explanations}
\label{sec:new-prelim-explanations}

Let $n\geq 1$ and $[n]=\{1,\ldots,n\}$. Each $i\in[n]$ is a
\emph{feature}, each $u\in\{0,1\}^n$ is an \emph{instance}, and a
\emph{Boolean classifier} is a function
$f\colon\{0,1\}^n\to\{0,1\}$, where $f(u)$ is the classification of
$u$. For $T\subseteq[n]$, write $u_T=(u_i)_{i\in T}$ and
$\bar T=[n]\setminus T$. Given $u,w\in\{0,1\}^n$, the instance
$(u_T,w_{\bar T})$ agrees with $u$ on $T$ and with $w$ on $\bar T$.
A set $T\subseteq[n]$ is a \emph{weak abductive explanation} (weak
AXp) for $u$, also called a sufficient reason for $u$, if
$f(u_T,w_{\bar T})=f(u)$ for every
$w_{\bar T}\in\{0,1\}^{|\bar T|}$. Thus, fixing the features in $T$ to
their values in $u$ forces the classification. An \emph{abductive
explanation} (AXp) is a subset-minimal weak
AXp~\cite{ignatiev2019,marquessilvaignatiev2022}. A feature $i\in[n]$ is
\emph{relevant} for $u$ if it belongs to some AXp for $u$, and
\emph{irrelevant} for $u$ otherwise~\cite{darwiche2020reasons,marquessilvaignatiev2022,huang2024failings}. 

\begin{example}\label{ex:kappa-new-prelim}
Consider the following parity-based modification of the four-feature
counterexample of \citet{huang2024failings}:
\[
\kappa(x_1,x_2,x_3,x_4)
=x_4(1\oplus x_1\oplus x_2\oplus x_3)
\]
at $u=(1,1,1,1)$, for which $\kappa(u)=0$.
Fixing
$u_1=u_2=u_3=1$ makes the parenthesized expression zero, so
$\{1,2,3\}$ is a weak AXp. Conversely, every weak AXp contains
$\{1,2,3\}$: if one of these features is left free, flipping it while
the other features keep their values in $u$, in particular $x_4=1$,
changes the output to~$1$. Hence, $\{1,2,3\}$ is the unique AXp.
Thus, features $1$, $2$, and $3$ are relevant for $u$, whereas feature
$4$ is irrelevant for $u$.\hfill\qed
\end{example}

\subsection{SHAP values}\label{sec:new-prelim-shap}

We consider exact interventional SHAP under the uniform background
distribution~\cite{shapley1953value,lundberglee2017,sundararajan2020many,janzing2020feature}. Let $W$ be uniform on
$\{0,1\}^n$, with independent coordinates. For an instance
$u\in\{0,1\}^n$ and $S\subseteq[n]$, define
\[
\phi_u(S)=\mathbb{E}[f(u_S,W_{\bar S})]
=\frac{1}{2^{|\bar S|}}
\sum_{w_{\bar S}\in\{0,1\}^{|\bar S|}}f(u_S,w_{\bar S}).
\]
Thus, $\phi_u(S)$ is the average prediction obtained by fixing the
features in $S$ to their values in $u$ and drawing the remaining
features independently and uniformly. The SHAP value of feature $i$
at $u$ is
\begin{multline*}
\SHAP_{f,u}(i) \ =\\
\sum_{S\subseteq[n]\setminus\{i\}}
\frac{|S|!(n-|S|-1)!}{n!}
\bigl(\phi_u(S\cup\{i\})-\phi_u(S)\bigr).
\end{multline*}
The difference is the marginal change caused by including $i$, and
the coefficient is the probability that precisely the features in
$S$ precede $i$ in a uniformly random ordering. Hence, SHAP averages
marginal contributions over all feature orderings. Throughout,
``SHAP'' refers to this background distribution.

\begin{example}\label{ex:kappa-shap-new-prelim}
For the classifier and instance in
Example~\ref{ex:kappa-new-prelim}, $\phi_u(S)=1/4$ and
$\phi_u(S\cup\{4\})=1/2$ for every $S\subseteq\{1,2,3\}$ with
$|S|\leq2$, whereas
$\phi_u(\{1,2,3\})=\phi_u([4])=0$. The Shapley weights for subset
sizes $0$, $1$, $2$, and $3$ are $1/4$, $1/12$, $1/12$, and $1/4$,
respectively,
from which we obtain:
\begin{align*}
\SHAP_{\kappa,u}(4)=\frac3{16}.
\end{align*}
By symmetry and direct evaluation,
\[
\SHAP_{\kappa,u}(1)=\SHAP_{\kappa,u}(2)
=\SHAP_{\kappa,u}(3)=-\frac7{48}.
\]
Thus, feature $4$ is irrelevant for $u$ but receives a nonzero SHAP
value whose magnitude exceeds that of every relevant feature. AXps
identify feature values that force the observed prediction, whereas
SHAP averages marginal contributions over all partially specified
instances.\hfill\qed
\end{example}

\subsection{Sign representation}
\label{sec:new-prelim-sign}\label{sec:shap-def}

For the spectral analysis, let
$\sigma\colon\{0,1\}^n\to\{-1,1\}^n$ be given by
$\sigma(z)_i=(-1)^{z_i}$, and let the sign function associated with
$f$ be $g\colon\{-1,1\}^n\to\{-1,1\}$, where
$g(\sigma(z))=(-1)^{f(z)}$. Thus, $0$ is encoded as $1$ and $1$ as
$-1$. For an instance $u\in\{0,1\}^n$, set $x=\sigma(u)$. A set is a
weak AXp, respectively an AXp, for $u$ with respect to $f$ if and only
if it is a weak AXp, respectively an AXp, for $x$ with respect to $g$.

Let $Y$ be uniform on $\{-1,1\}^n$ and define
\begin{multline}
\label{eq-mu-x-sign}
\nu_x(S)=\mathbb{E}[g(Y)\mid Y_S=x_S]\\
=\frac{1}{2^{|\bar S|}}
\sum_{y_{\bar S}\in\{-1,1\}^{|\bar S|}}g(x_S,y_{\bar S}).
\end{multline}
Since $g(\sigma(z))=1-2f(z)$, we have
$\nu_x(S)=1-2\phi_u(S)$ and therefore $\SHAP_{g,x}(i)=-2\SHAP_{f,u}(i)$.
Thus, the sign representation preserves both vanishing and
magnitude comparisons of SHAP values.

\paragraph{Scope of the analysis.}
From now on, we work with sign functions. Nevertheless, the value
function $\nu_x$ and the SHAP score extend naturally to arbitrary
real-valued functions on $\{-1,1\}^n$. Whenever we invoke linearity,
we work in this ambient vector space.

\section{Spectral Characterizations of Explanation Notions}\label{sec:new-spectral-char}

We use the Walsh--Hadamard transform to study SHAP and logic-based
explanations within a common framework. This perspective makes their
similarities and differences easier to identify.

We proceed in two stages. First, we review the Walsh--Hadamard
transform and introduce an instance-dependent signed spectrum, from
which we obtain a new characterization of weak AXps. Second, we
express SHAP and feature irrelevancy using the same coefficients. This
exposes the structural difference between the SHAP score and formal
relevancy: the former applies weights to spectral terms, whereas the
latter requires exact cancellation. Theorem~\ref{thm:new-spectral-shap}
is the uniform-background, sign-representation reformulation of the
SHAP formula by \citet{gorji2025neurips}; the remaining
characterizations in this section are contributions of this paper.
Throughout, fix a sign function
$g\colon\{-1,1\}^n\to\{-1,1\}$ and an instance
$x\in\{-1,1\}^n$, and omit them from the notation whenever no
ambiguity arises.

\subsection{Walsh--Hadamard transform}\label{sec:new-wht}

Any real-valued function on $\{-1,1\}^n$ can be identified with the
vector of its values on the $2^n$ possible instances. These functions
therefore form a vector space of dimension $2^n$. We equip this space
with the following inner product
\[
\langle h_1,h_2\rangle
=\mathbb{E}[h_1(Y)h_2(Y)]
=2^{-n}\sum_{y\in\{-1,1\}^n}h_1(y)h_2(y),
\]
where $Y$ is uniform on $\{-1,1\}^n$.
For each $S\subseteq[n]$, define the parity function
$\chi_S(y)=\prod_{j\in S}y_j$, with $\chi_\emptyset=1$. Its value
records the joint sign pattern of the features in $S$: it changes sign
whenever an odd number of those feature signs is flipped. The $2^n$
parity functions $\{\chi_S:S\subseteq[n]\}$ form an orthonormal
basis:
$\langle\chi_S,\chi_T\rangle=1$ when $S=T$ and $0$ otherwise.
Consequently, every real-valued function on $\{-1,1\}^n$ has a unique
representation in this basis. With the above normalization, the
\emph{Walsh--Hadamard transform} of $g$ is the coefficient vector
$(\hat g(S))_{S\subseteq[n]}$ obtained by expressing the value vector
$(g(y))_{y\in\{-1,1\}^n}$ in the parity basis, where
\[
\hat g(S)=\langle g,\chi_S\rangle
=\mathbb{E}[g(Y)\chi_S(Y)].
\]
Conversely, $g$ is recovered from its transform coefficients by the
Fourier inversion formula:
\begin{equation}
    g(y)=\sum_{S\subseteq[n]}\hat g(S)\chi_S(y).
    \label{eq:new-fourier-expansion}
\end{equation}
For example, when $n=2$, this expansion reads
\[
g(y_1,y_2)=\hat g(\emptyset)+\hat g(\{1\})y_1
+\hat g(\{2\})y_2+\hat g(\{1,2\})y_1y_2.
\]
Thus, $\hat g(\emptyset)=\mathbb{E}[g]$ is a global baseline,
singleton coefficients describe first-order effects in the parity
basis, and coefficients indexed by larger sets describe higher-order
interactions. The cardinality $|S|$ is called the \emph{Fourier level}
of the coefficient.

\subsection{The signed spectrum and weak AXps}\label{sec:new-signed-spectrum}

The Fourier coefficients are global properties of $g$, whereas an
explanation is local to an instance. To align the two, define the
signed coefficient
$a_{U,g}(x)=\hat g(U)\chi_U(x)$ for each $U\subseteq[n]$. This is
precisely the value contributed by the $U$-indexed term of
Equation~\eqref{eq:new-fourier-expansion} at $x$; in particular,
$g(x)=\sum_{U\subseteq[n]}a_{U,g}(x)$. 
Given that $g$ and $x$ are fixed, we abbreviate $a_{U,g}(x)$ as $a_U$ and the function $\nu_x$ defined in~\eqref{eq-mu-x-sign} as~$\nu$.

\begin{proposition}\label{prop:new-value-spectrum}
For every $S\subseteq[n]$: ${\displaystyle \nu(S)=\sum_{U\subseteq S}a_U
}$.
\end{proposition}
Proposition~\ref{prop:new-value-spectrum} is the bridge between
Fourier analysis and local explanation. Conditional averaging removes
every term involving a feature outside the fixed feature set, so
$\nu(S)$ is
obtained by summing exactly the signed coefficients whose index sets
are contained in $S$. In particular,
$\nu(\emptyset)=\hat g(\emptyset)=\mathbb{E}[g]$ and
$\nu([n])=g(x)$. Since $g$ is sign-valued, $T$ is a weak AXp exactly
when $\nu(T)=g(x)$, which yields the following new characterization.

\begin{theorem}\label{thm:new-axp-spectral}
A set $T\subseteq[n]$ is a weak AXp for $x$ if and only if
\[
    \sum_{U\not\subseteq T}a_U=0.
\]
\end{theorem}
Indeed, the full signed spectrum sums to $g(x)$, whereas
Proposition~\ref{prop:new-value-spectrum} shows that $\nu(T)$ retains
only terms indexed by subsets of $T$. Theorem~\ref{thm:new-axp-spectral}
therefore says that $T$ is a weak AXp precisely when the omitted
spectral mass cancels to zero. The omitted terms need not vanish
individually; their effects may cancel each other.

\begin{example}\label{ex:weak-axp-cancellation}
Consider the classifier and instance from
Examples~\ref{ex:kappa-new-prelim} and~\ref{ex:kappa-shap-new-prelim}
in the sign representation. The associated sign function is
\[
g(y_1,y_2,y_3,y_4)
=\frac12\bigl(1+y_4-y_1y_2y_3+y_1y_2y_3y_4\bigr)
\]
and the associated instance is $x=(-1,-1,-1,-1)$. Its only nonzero
signed coefficients at~$x$ are
\[
\begin{aligned}
a_{\emptyset}&=\frac12, &
a_{\{4\}}&=-\frac12,\\
a_{\{1,2,3\}}&=\frac12, &
a_{\{1,2,3,4\}}&=\frac12.
\end{aligned}
\]
From Examples~\ref{ex:kappa-new-prelim}
and~\ref{ex:kappa-shap-new-prelim}, we know that
$T=\{1,2,3\}$ is a weak AXp. The nonzero coefficients indexed by sets
not contained in~$T$ cancel:
\[
a_{\{4\}}+a_{\{1,2,3,4\}}=-\frac12+\frac12=0.
\]
By contrast, $T'=\{1,2\}$ is not a weak AXp. For this set, the
nonzero coefficients indexed by sets not contained in~$T'$ do not
cancel:
\[
a_{\{4\}}+a_{\{1,2,3\}}+a_{\{1,2,3,4\}}
=-\frac12+\frac12+\frac12=\frac12\neq0.
\]
Thus, the two sets illustrate both directions of the cancellation
criterion in Theorem~\ref{thm:new-axp-spectral}.\hfill\qed
\end{example}

\subsection{Feature-specific spectral characterizations}\label{sec:new-feature-spectrum}

We now use the same signed spectrum to compare numerical feature
attribution with formal feature relevancy. We begin with SHAP. The next
theorem is not a new contribution; it is the uniform-background,
sign-function reformulation of the SHAP expression proved by
\citet{gorji2025neurips}. We state it explicitly because it supplies
the prior-work attribution formula that our new characterizations place
in the same spectral language.

\begin{theorem}\label{thm:new-spectral-shap}
For every feature $i\in[n]$,
\[
    \SHAP(i)=\sum_{U\subseteq[n] \,:\, i\in U}\frac{a_U}{|U|}.
\]
\end{theorem}

The formula gives a direct spectral interpretation of SHAP: a term
indexed by $U$ contributes only to features in $U$, and its signed
value $a_U$ is divided equally among those $|U|$ features. Hence,
higher-order interactions receive smaller per-feature weights.

The central contribution of this section is that the same
coefficients also characterize formal irrelevancy, a logical property
defined through minimal explanations rather than average marginal
contributions.

\begin{theorem}\label{thm:new-spectral-irrel}
For every feature $i\in[n]$, $i$ is irrelevant for $x$ if and only if, for every $S\subseteq[n]\setminus\{i\}$ such that $S\cup\{i\}$ is a weak AXp for $x$, it holds that
\[
    \sum_{U\subseteq S\cup\{i\} \,:\, i\in U}a_U=0.
\]
In particular, irrelevancy implies that
\[
    \sum_{U\subseteq[n]\,:\,i\in U}a_U=0.
\]
\end{theorem}

To interpret the condition, observe from
Proposition~\ref{prop:new-value-spectrum} that the displayed sum is
$\nu(S\cup\{i\})-\nu(S)$. Thus, whenever $S\cup\{i\}$ is sufficient,
the condition says that removing $i$ preserves sufficiency. Requiring
this for every such set is exactly what prevents $i$ from occurring
in a minimal explanation.

Table~\ref{tab:spectral-forms} collects the four formulas. SHAP
weights the coefficients that contain $i$ by $1/|U|$, whereas the
formal notions require unweighted cancellations of the same
coefficients. This is where numerical attribution can diverge from
formal explanation.

\begin{table}[t]
\centering
{\small
\begin{tabular}{@{}ll@{}}
\toprule
Notion & Spectral form \\
\midrule
$\nu(S)$ & $\sum_{U\subseteq S} a_U$ \\
$T$ is a weak AXp & $\sum_{U\not\subseteq T} a_U = 0$ \\
$\SHAP(i)$ & $\sum_{U\ni i} a_U/|U|$ \\
$i$ is irrelevant & $\sum_{i\in U\subseteq S} a_U=0$ for all weak AXps $S\ni i$ \\
\bottomrule
\end{tabular}}
\caption{The conditional prediction $\nu(S)$, weak AXps, SHAP, and irrelevance in terms of the signed coefficients $a_U=\hat g(U)\chi_U(x)$. Only SHAP reweights them.}
\label{tab:spectral-forms}
\end{table}

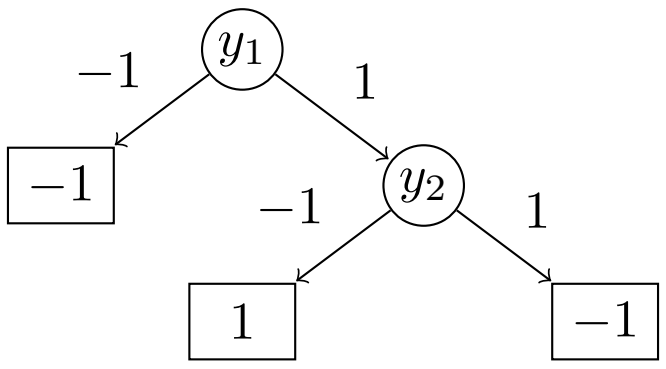
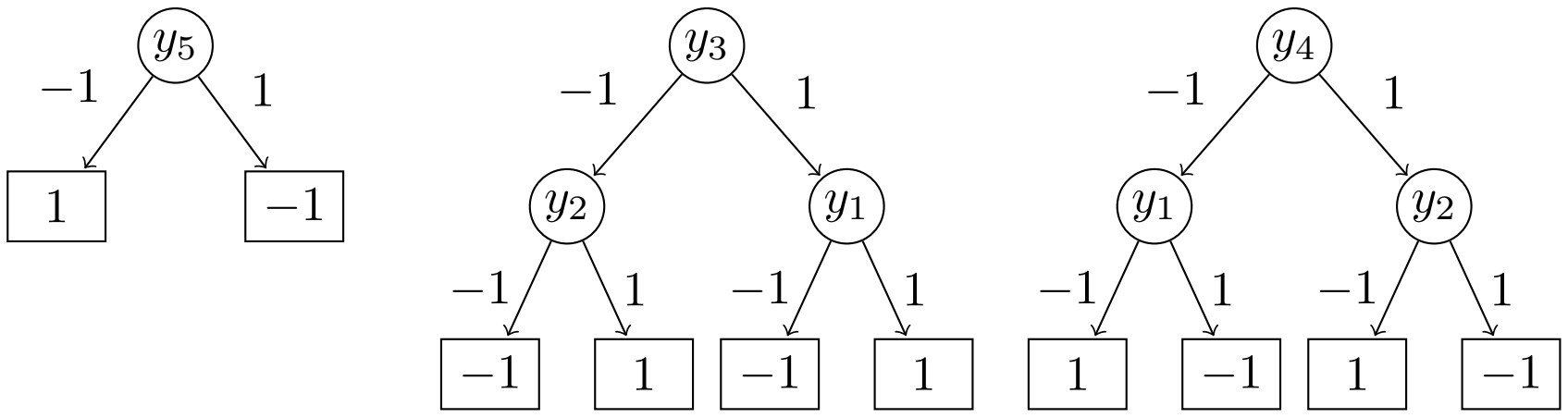
\begin{figure*}[t]
    \begin{subfigure}[b]{0.25\textwidth}
        \begin{center}
        \begin{tikzpicture}[
  test/.style={circle,draw,inner sep=1.4pt},
  leaf/.style={rectangle,draw,minimum width=7mm,minimum height=5mm,align=center},
  edge/.style={->,shorten >=0.5pt}
]
\node[test] (r) at (0,0.9) {$y_1$};
\node[leaf] (l1) at (-1.2,0) {$-1$};
\node[test] (n2) at (1.2,0) {$y_2$};
\node[leaf] (l2) at (0,-0.9) {$1$};
\node[leaf] (l3) at (2.4,-0.9) {$-1$};
\draw[->,shorten >=0.5pt] (r) -- node[midway,above left] {$-1$} (l1);
\draw[->,shorten >=0.5pt] (r) -- node[midway,above right] {$1$} (n2);
\draw[->,shorten >=0.5pt] (n2) -- node[midway,above left] {$-1$} (l2);
\draw[->,shorten >=0.5pt] (n2) -- node[midway,above right] {$1$} (l3);
\end{tikzpicture}
\end{center}
        \caption{A decision tree.}
        \label{fig:primera}
    \end{subfigure}
    \hfill
    \begin{subfigure}[b]{0.72\textwidth}
\begin{center}
\begin{tikzpicture}[
  test/.style={circle,draw,inner sep=1.4pt},
  leaf/.style={rectangle,draw,minimum width=7mm,minimum height=5mm,align=center},
  edge/.style={->,shorten >=0.5pt}
]
\begin{scope}[xshift=0cm]
\node[test] (t1r) at (0,1.7) {$y_5$};
\node[leaf] (t1l) at (-0.85,0.55) {$1$};
\node[leaf] (t1u) at (0.85,0.55) {$-1$};
\draw[edge] (t1r) -- node[midway,above left] {$-1$} (t1l);
\draw[edge] (t1r) -- node[midway,above right] {$1$} (t1u);
\end{scope}

\begin{scope}[xshift=3.8cm]
\node[test] (t2r) at (0,1.7) {$y_3$};
\node[test] (t2a) at (-1.0,0.55) {$y_2$};
\node[test] (t2b) at (1.0,0.55) {$y_1$};
\node[leaf] (t2al) at (-1.55,-0.65) {$-1$};
\node[leaf] (t2ar) at (-0.45,-0.65) {$1$};
\node[leaf] (t2bl) at (0.45,-0.65) {$-1$};
\node[leaf] (t2br) at (1.55,-0.65) {$1$};
\draw[edge] (t2r) -- node[midway,above left] {$-1$} (t2a);
\draw[edge] (t2r) -- node[midway,above right] {$1$} (t2b);
\draw[edge] (t2a) -- node[midway,left] {$-1$} (t2al);
\draw[edge] (t2a) -- node[midway,right] {$1$} (t2ar);
\draw[edge] (t2b) -- node[midway,left] {$-1$} (t2bl);
\draw[edge] (t2b) -- node[midway,right] {$1$} (t2br);
\end{scope}

\begin{scope}[xshift=8.0cm]
\node[test] (t3r) at (0,1.7) {$y_4$};
\node[test] (t3a) at (-1.0,0.55) {$y_1$};
\node[test] (t3b) at (1.0,0.55) {$y_2$};
\node[leaf] (t3al) at (-1.55,-0.65) {$1$};
\node[leaf] (t3ar) at (-0.45,-0.65) {$-1$};
\node[leaf] (t3bl) at (0.45,-0.65) {$1$};
\node[leaf] (t3br) at (1.55,-0.65) {$-1$};
\draw[edge] (t3r) -- node[midway,above left] {$-1$} (t3a);
\draw[edge] (t3r) -- node[midway,above right] {$1$} (t3b);
\draw[edge] (t3a) -- node[midway,left] {$-1$} (t3al);
\draw[edge] (t3a) -- node[midway,right] {$1$} (t3ar);
\draw[edge] (t3b) -- node[midway,left] {$-1$} (t3bl);
\draw[edge] (t3b) -- node[midway,right] {$1$} (t3br);
\end{scope}
\end{tikzpicture}
\end{center}
        \caption{An ensemble of decision trees.}
        \label{fig:segunda}
    \end{subfigure}

    \caption{Classifiers used in the examples: (a) the decision tree of Example~\ref{ex:decision-tree-tight}; (b) the three trees whose majority vote is the classifier of Example~\ref{ex:ensemble-committee}.}
    \label{fig:compuesta}
\end{figure*}
\section{Understanding and Bounding the SHAP--Irrelevancy Gap}\label{sec:gap}

The previous section showed why SHAP and feature irrelevancy can
disagree. For an irrelevant feature, its spectral contributions cancel
when added directly, but SHAP first scales them according to their
Fourier level. This section asks when that reweighting has a limited
effect. We first group the contributions by level and derive a general
bound. We then use classifier structure, specifically decision-tree
depth and ensemble size, to obtain guarantees that do not depend on the
number of input features.

\subsection{Spectral concentration}\label{sec:spectral-concentration}

Let $g\colon\{-1,1\}^n\to\{-1,1\}$ be a sign-valued classifier,
and let $x\in\{-1,1\}^n$ be the instance being explained. Given a feature $i$, rather than track every signed coefficient involving $i$,
we group them by Fourier level. Writing
$a_U=a_{U,g}(x)$, let $\tau_{i,k}$ denote the net signed contribution at
level $k$:
\[
\tau_{i,k}=\sum_{U\subseteq[n] \,:\, i\in U\wedge |U|=k}a_U.
\]
By Theorem~\ref{thm:new-spectral-shap},
$\SHAP_{g,x}(i)=\sum_{k=1}^n\tau_{i,k}/k$, whereas
Theorem~\ref{thm:new-spectral-irrel} gives
$\sum_{k=1}^n\tau_{i,k}=0$ when $i$ is irrelevant. Thus, disagreement can
arise only because SHAP assigns different weights to different levels.
The next theorem quantifies this effect.

\begin{theorem}\label{thm:gap}
Let $i\in[n]$ be irrelevant for $x$, and assume that $1\leq\ell\leq u\leq n$ and $\tau_{i,k} = 0$ whenever $k < \ell$ or $k > u$. Then
\[
|\SHAP_{g,x}(i)|
\leq \frac12\left(\frac1\ell-\frac1u\right)
\sum_{k=\ell}^{u}|\tau_{i,k}|.
\]
In particular, if the level masses vanish outside a single level, then
$\SHAP_{g,x}(i)=0$.
\end{theorem}

The bound separates two factors: the variation of the SHAP weights
over the active levels and the total absolute mass on those levels.
Cancellations within a level are already captured by $\tau_{i,k}$; only
cancellations across levels can be disrupted by the weights. If a
single level is active, irrelevancy forces its net mass to be zero, and
therefore $\SHAP_{g,x}(i)=0$. More generally, a narrower range of active
levels yields more similar weights and a stronger bound.

\begin{example}\label{ex:sign-reweighting-gap}
Return to the sign function, instance, and feature~$4$ from
Example~\ref{ex:weak-axp-cancellation}. The two terms involving
feature~$4$ lie at levels $1$ and $4$, so
$\tau_{4,1}=-1/2$, $\tau_{4,4}=1/2$, and all other $\tau_{4,k}$ vanish. Although
their unweighted sum is zero, SHAP reweights them:
\[
\SHAP_{g,x}(4)=a_{\{4\}}+\frac{a_{\{1,2,3,4\}}}{4}
=-\frac12+\frac18=-\frac38.
\]
Here $\ell=1$ and $u=4$, and the bound in Theorem~\ref{thm:gap} is exact.\hfill\qed
\end{example}

Examples~\ref{ex:weak-axp-cancellation}
and~\ref{ex:sign-reweighting-gap}  compare two ways of aggregating the same signed coefficients. In Example~\ref{ex:weak-axp-cancellation}, the coefficients are added without weights and cancel exactly, certifying the weak AXp. In Example~\ref{ex:sign-reweighting-gap}, SHAP multiplies the two coefficients by $1$ and $1/4$ before adding them, so the cancellation is no longer preserved. Theorem~\ref{thm:gap} bounds the effect of this reweighting.

\subsection{Tree-based classifiers and ensembles}\label{sec:tree-based-models}

The preceding bound is expressed in spectral quantities that may be
difficult to inspect directly. For tree-based classifiers, depth
provides a structural alternative: a decision tree of depth $d$
computes a function of Fourier degree at most
$d$~\cite{odonnell2014}. For a decision tree $t$, we use $\tau_{i,k}$ as
defined in the preceding subsection, with $g$ replaced by $t$.
Theorem~\ref{thm:gap} with $\ell=1$ and $u=d$ then gives the following
corollary.

\begin{corollary}\label{cor:decision-tree-spectral}
Let $t\colon\{-1,1\}^n\to\{-1,1\}$ be computed by a decision tree of
depth $d\geq1$. For every instance $x\in\{-1,1\}^n$ and every feature
$i\in[n]$ that is irrelevant for~$x$,
\[
    |\SHAP_{t,x}(i)|
    \leq
    \frac12\left(1-\frac1d\right)
    \sum_{k=1}^{d}|\tau_{i,k}|.
\]
\end{corollary}

The corollary still depends on the spectral masses $|\tau_{i,k}|$. The next
result removes this dependence and gives a worst-case guarantee
determined entirely by depth.

\begin{theorem}\label{thm:decision-tree-gap}
Let $t\colon\{-1,1\}^n\to\{-1,1\}$ be computed by a decision tree of
depth $d\geq1$. For every instance $x\in\{-1,1\}^n$ and every feature
$i\in[n]$ that is irrelevant for~$x$,
\[
    |\SHAP_{t,x}(i)|
    \leq
    1-\frac{2(1-2^{-d})}{d}.
\]
Moreover, the bound is tight for every $d\geq2$ and every $n\geq d$.
\end{theorem}

The bound is dimension-free: it depends on $d$, not $n$. Since it
increases with $d$, shallower trees provide a stronger guarantee for
irrelevant features.

\emph{Proof idea.} The features tested on the path of $x$ form a weak
AXp, which contains an AXp~$A$; let $a=|A|\leq d$, and note that
$i\notin A$. If $s$ features of $A$ precede $i$ in a random ordering,
the other $a-s$ take their values in $x$ with probability
$2^{-(a-s)}$, and the output is then forced whatever the value of
feature~$i$. Hence, the marginal contribution of $i$ is at most
$1-2^{-(a-s)}$ in absolute value. As $s$ is uniform on
$\{0,\ldots,a\}$, averaging gives a bound that increases with~$a$ and
equals the stated one at $a=d-1$; the case $a=d$ uses that the last
test on the path leads to two leaves. Equality holds for
$z_1\vee(\neg z_2\wedge\cdots\wedge\neg z_d)$ at the all-zero instance.

\begin{example}\label{ex:decision-tree-tight}
Let $t$ be computed by the decision tree of depth $d=2$ in Figure \ref{fig:primera}.
At $x=(1,1)$, the output is~$-1$. The set $\{2\}$ is a weak AXp because $y_2=1$ forces this output, whereas neither $\emptyset$ nor $\{1\}$ is a weak AXp, since the output changes to $1$ at $(1,-1)$. Thus, $\{2\}$ is the unique AXp and feature $1$ is irrelevant. A direct calculation gives $\SHAP_{t,x}(1)=1/4$, which equals the bound in Theorem~\ref{thm:decision-tree-gap} for $d=2$.\hfill\qed
\end{example}

Decision trees are often deployed in ensembles. Majority voting is a
canonical aggregation rule in ensemble learning
\cite{dietterich2000ensembles}; it underlies the original random forest
classifier, where each tree casts a vote~\cite{breiman2001random}.
This motivates our focus on majority-vote ensembles. A majority vote
of shallow trees need not itself be a shallow decision tree, so
Theorem~\ref{thm:decision-tree-gap} does not apply directly to the
combined classifier. The following result instead depends on both the
number and the depth of the base trees.

\begin{theorem}\label{thm:forest-severity}
Let $h\colon\{-1,1\}^n\to\{-1,1\}$ be the majority vote of an odd number~$k$ of decision trees of depth at most~$d$. Then, for every instance $x\in\{-1,1\}^n$ and every feature $i\in[n]$ that is irrelevant for~$x$,
\[
|\SHAP_{h,x}(i)|
\leq
1-\frac{2-2^{-d(k+1)/2}}{d(k+1)/2+1}.
\]
\end{theorem}

The bound depends only on the tree depth and the number of votes, not
on the number of input features. Unlike the single-tree guarantee, it
weakens as the ensemble grows: for fixed $d>0$, the right-hand side
increases with $k$ and approaches~$1$.
The proof builds a weak AXp from the paths of $x$ in $(k+1)/2$ trees
that vote $h(x)$; it has at most $d(k+1)/2$ features, and the
averaging argument of Theorem~\ref{thm:decision-tree-gap} applies to
it.

\begin{example}\label{ex:ensemble-committee}
Let $n=5$, and let $h$ be the majority vote of the three decision trees in Figure \ref{fig:segunda}, each of depth at most two.
At $x=(-1,1,-1,-1,1)$, the votes are $(-1,1,1)$, so $h(x)=1$. An exhaustive check shows that $\{1,2,3,4\}$ is the unique AXp for~$x$. Hence, feature~$5$ is irrelevant, although an exact computation gives
\[
\SHAP_{h,x}(5)=-\frac{8}{15}.
\]
Theorem~\ref{thm:forest-severity}, with $k=3$ and $d=2$, gives
\[
|\SHAP_{h,x}(5)|
\leq
1-\frac{2-2^{-4}}{5}
=\frac{49}{80}.
\]
Thus, the ensemble guarantee is satisfied. At the same time, $8/15>2\cdot1/4$, so this irrelevant feature receives an attribution whose magnitude is more than twice the sharp upper bound from Theorem~\ref{thm:decision-tree-gap} for an irrelevant feature of a single depth-two tree. This shows that the depth of the base trees alone cannot guarantee the same bound for their majority vote.\hfill\qed
\end{example}

\subsection{Relevance certificate and empirical evidence}\label{sec:certificate-empirical}

Read contrapositively, the two bounds certify relevance from the SHAP
value alone.

\begin{corollary}\label{cor:relevance-certificate}
Let $t\colon\{-1,1\}^n\to\{-1,1\}$ be computed by a decision tree of
depth $d\geq1$, and let $x\in\{-1,1\}^n$ and $i\in[n]$. If
\[
    |\SHAP_{t,x}(i)|
    >
    1-\frac{2(1-2^{-d})}{d},
\]
then $i$ is relevant for~$x$. Similarly, if $h$ is the majority vote
of an odd number~$k$ of decision trees of depth at most~$d$ and
$|\SHAP_{h,x}(i)|$ exceeds the bound of
Theorem~\ref{thm:forest-severity}, then $i$ is relevant for~$x$.
\end{corollary}

The tree threshold is $1/4$, $5/12$, and $17/32$ at depths $2$, $3$,
and $4$ (half of this on the $\{0,1\}$ scale of
Section~\ref{sec:new-prelim-shap}) and tends to~$1$ as $d$ grows. The
certificate is therefore most informative for shallow trees and small
ensembles, and it is one-sided: a magnitude at or below the threshold is
inconclusive.

\paragraph{Empirical evidence.}
We computed SHAP and relevance exactly, from full truth tables, for
decision trees, majority votes of $3$ to $15$ trees of depth $2$ to
$4$, and random forests of $100$ trees, trained on ten binarized PMLB
and UCI benchmarks (four for votes with $k\geq9$) with $15$ to $22$ features: adult, breast cancer,
hepatitis, kr-vs-kp, mushroom, spambase, tic-tac-toe, and the three
MONK problems (Table~\ref{tab:empirical}; Appendix~\ref{app:empirical} has the
complete study). SHAP is nonzero for $98$--$100\%$ of the irrelevant
features that a model uses. Reversals, in which an irrelevant feature
outranks a relevant one, do not occur at depth~$2$ but affect $44\%$
of the instances at depth~$4$ and $82\%$ at depth~$8$; for random
forests the rate is $54\%$. The certificate confirms $66\%$ of the
relevant features at depth~$2$, but only $16\%$ at depth~$4$.

\begin{table}[t]
\centering
{\small
\begin{tabular}{@{}lccc@{}}
\toprule
Model & Nonzero & Reversal & Certified \\
\midrule
Tree, $d=2$ & 100 & 0 & 66 \\
Tree, $d=4$ & 98 & 44 & 16 \\
Tree, $d=8$ & 98 & 82 & 2 \\
Majority votes & 98--100 & 18--89 & 0.1--16 \\
Random forest & 100 & 54 & -- \\
\bottomrule
\end{tabular}}
\caption{Results in \%. Nonzero: used irrelevant features with $\SHAP\neq0$. Reversal: instances where an irrelevant feature outranks a relevant one. Certified: relevant features above the threshold of Corollary~\ref{cor:relevance-certificate}.}
\label{tab:empirical}
\end{table}

\section{Linear Spectral Indices: Expressive Power and Limitations}\label{sec:linear-spectral-indices}

So far, both our attribution formulas and our explanation conditions
have been expressed through linear combinations of the signed
coefficients $a_U$. The weak-AXp and irrelevancy characterizations use
unweighted sums, whereas SHAP uses level-dependent weights. This
suggests that linearity may provide a general spectral framework rather
than a property specific to SHAP.

Indeed, many other attribution indices share this
structure~\cite{covert2021removing}. We first
show that Banzhaf, semivalues, WeightedSHAP, and matching-score feature
importance are all linear in the coefficients $a_U$. This common
structure leads to a fundamental question: can a suitable linear index
resolve the inconsistency with formal feature relevance by vanishing
exactly for irrelevant features? This section gives a negative answer.
For $n\geq2$, no linear spectral index can do so, even when its weights
may depend on the instance and the observed classification.

Formally, an index $\mathrm{J}$ is a \emph{linear spectral index} if
there are weights $w^{b}_{x,i,U}\in\mathbb{R}$, indexed by
$b\in\{-1,1\}$ and independent of the sign function $g$, such that
\[
\mathrm{J}_{g,x}(i)
=\sum_{U\subseteq[n]}w^{g(x)}_{x,i,U}\,a_U.
\]

Theorem~\ref{thm:new-spectral-shap} shows that SHAP belongs to this
class by taking $w^{b}_{x,i,U}=1/|U|$ when $i\in U$ and
$w^{b}_{x,i,U}=0$ otherwise.

\subsection{Other linear spectral indices}\label{sec:other-linear-spectral-indices}

We now show that the same linear representation extends beyond SHAP.
Throughout this subsection, $S$ denotes a feature subset and $U$
indexes signed spectral coefficients.

\paragraph{Banzhaf value.}
The Banzhaf value was introduced as a power index and later studied
through multilinear extensions
\cite{banzhaf1965weighted,owen1975multilinear,dubeyshapley1979banzhaf}.
It has also been used as a feature-attribution score in
XAI~\cite{liu2024kernelbanzhaf,DBLP:journals/pacmmod/AbramovichDF0O24,DBLP:journals/corr/abs-2501-02356}. It assigns the same weight to every
feature subset not containing the feature:
\[
\Bz(i)=\frac{1}{2^{n-1}}
\sum_{S\subseteq[n]\setminus\{i\}}
\bigl(\nu(S\cup\{i\})-\nu(S)\bigr).
\]
By Proposition~\ref{prop:new-value-spectrum}, the coefficients $a_U$
are precisely the Harsanyi dividends of $\nu$. Hence, the
Harsanyi-dividend representation of the Banzhaf value
\cite{harsanyi1959bargaining,besner2020valuedividends} gives the
spectral decomposition
\[
\Bz(i)=
\sum_{U\subseteq[n] \,:\, i\in U}
\frac{a_U}{2^{|U|-1}}.
\]
Thus, the weight of a coefficient involving $i$ decreases geometrically with $|U|$.

\paragraph{Semivalues.}
Semivalues form a symmetric family of probabilistic values~\cite{dubey1981semivalues,weber1988probabilistic}, and variants of this family have been used for feature attribution in XAI~\cite{kwon2022weighted}. Given $p_0,\ldots,p_{n-1}\geq0$ satisfying
$\sum_{s=0}^{n-1}\binom{n-1}{s}p_s=1$, define
\[
\psi(i)=
\sum_{S\subseteq[n]\setminus\{i\}}
 p_{|S|}\bigl(\nu(S\cup\{i\})-\nu(S)\bigr).
\]
Its spectral decomposition is
\[
\psi(i)=
\sum_{U\subseteq[n] \,:\, i\in U}
\alpha_{|U|}a_U,
\]
where
\[
\alpha_k=
\sum_{s=k-1}^{n-1}
\binom{n-k}{s-k+1}p_s.
\]

\paragraph{WeightedSHAP.}
WeightedSHAP is an XAI feature-attribution method that learns how much weight to assign to marginal contributions from feature subsets of each size~\cite{kwon2022weighted}. Given $\lambda_0,\ldots,\lambda_{n-1}\geq0$ independent of $g$ with $\sum_{s=0}^{n-1}\lambda_s=1$, its score is
\[
\mathrm{WShap}_{\lambda}(i)=
\sum_{S\subseteq[n]\setminus\{i\}}
\frac{\lambda_{|S|}}{\binom{n-1}{|S|}}
\bigl(\nu(S\cup\{i\})-\nu(S)\bigr).
\]
Its spectral decomposition is
\[
\mathrm{WShap}_{\lambda}(i)=
\sum_{U\subseteq[n] \,:\, i\in U}
\omega_{|U|}a_U,
\]
where
\[
\omega_k=
\sum_{s=k-1}^{n-1}
\lambda_s
\frac{\binom{n-k}{s-k+1}}{\binom{n-1}{s}}.
\]
Thus, the learned subset-size weights determine a corresponding sequence of spectral weights.

\paragraph{Matching-score feature importance.}
The matching-score method of formal XAI~\cite{marquessilva-fis} uses the value function $c_m(S)=(1+g(x)\nu(S))/2$, the probability that a completion of $x_S$ receives the classification of~$x$, and defines $\operatorname{MS}(i)$ as the Shapley value of feature~$i$ for~$c_m$. Since $c_m$ is affine in~$\nu$,
\[
\operatorname{MS}(i)=
\frac{g(x)}{2}
\sum_{U\subseteq[n] \,:\, i\in U}
\frac{a_U}{|U|}.
\]
Thus, it applies the weights $g(x)/(2|U|)$ to the coefficients involving feature~$i$.

\subsection{An impossibility result for linear indices}\label{sec:linear-index-impossibility}

The examples above suggest a natural way to address the inconsistency
with formal feature relevance. Since these indices differ only in how
they weight the coefficients $a_U$, one might hope to choose weights
that make the score vanish exactly for irrelevant features. Such an
index must satisfy both directions: every irrelevant feature must
receive score zero, and every relevant feature must receive a nonzero
score.

At first sight, the spectral characterizations make this goal seem
plausible. Both linear indices and the irrelevancy conditions combine
the same coefficients $a_U$. The difference is that irrelevancy
requires several cancellations, determined by the weak AXps at the
instance, whereas a linear index reduces the spectrum to a single
weighted sum. The following theorem shows that no choice of linear
weights can detect relevance exactly by a zero test.

\begin{theorem}\label{thm:no-linear-relevance}
For every $n\geq2$, there is no linear spectral index $\mathrm{J}$ such
that, for every $g$, $x$, and $i$,
\[
\mathrm{J}_{g,x}(i)=0
\quad \text{ if and only if }\quad
i\text{ is irrelevant for }x.
\]
\end{theorem}

\emph{Proof idea.} For fixed $x$, $i$, and $g(x)$, a linear spectral
index is a linear functional of~$g$, because every $a_U$ depends
linearly on~$g$. Let $n=2$ and consider the Boolean classifiers $0$,
$\neg z_1\wedge z_2$, $z_2$, and $z_1\wedge z_2$ at $u=(0,0)$, with
sign functions $g_0$, $g_1$, $g_2$, and $g_\star$. Feature~$1$ is
irrelevant for the first three and relevant for the fourth, all four
classify $u$ as~$0$, and $g_\star=g_0-g_1+g_2$. Hence, an index that
vanishes on $g_0$, $g_1$, and $g_2$ also vanishes on $g_\star$.
Ignoring additional features extends the argument to $n>2$.

The weights may depend on the instance, the feature, the index set
$U$, and the value $g(x)$; in particular, the result applies to
matching-score feature importance. The obstruction is linearity
itself, not the particular weights, which motivates the polynomial
construction of the next section.

\paragraph{Related frameworks.}
Theorem~\ref{thm:no-linear-relevance} also separates two frameworks
that are close to ours. \citet{deng2024unifying} unify fourteen
attribution methods as allocations of Taylor interaction effects; the
methods whose allocation weights do not depend on the model are linear
in the classifier, hence linear spectral indices, and none of them
detects relevance exactly. Conversely, the three aggregations of abductive explanations studied
by \citet{izza-aaai24}, the Holler--Packel, Deegan--Packel, and
responsibility indices, are nonzero exactly on the features that occur
in some AXp, so none of them is a linear spectral index.

\section{A Uniform Polynomial Index for Exact Relevancy}\label{sec:polynomial-spectral-indices}
The impossibility result of the previous section applies to indices
that combine the signed coefficients $a_U$ linearly. We now ask
whether these coefficients can still support exact feature relevance
once linearity is dropped. Our goal is a proof of concept: we do not
claim that the construction below is a definitive attribution index.
Instead, it shows that the spectral framework is expressive enough to
define a score that vanishes exactly for irrelevant features. Thus, the
previous impossibility is a limitation of linear indices, not of the
representation by the coefficients $a_U$.

Fix a sign function $g\colon\{-1,1\}^n\to\{-1,1\}$ and an instance $x\in\{-1,1\}^n$, and omit them from the notation. For a feature $i\in[n]$ and $T\subseteq[n]\setminus\{i\}$, define
\[
P_i(T)=\sum_{U\subseteq T}a_{U\cup\{i\}},
\qquad
Q(T)=\sum_{U\subseteq T}a_U.
\]
For every integer $m\geq0$, define the polynomial
\[
\Phi_m(t)=\prod_{r=1}^{2^m}
\left(1-\frac{2^{m-1}}{r}(1-t)\right).
\]
By Proposition~\ref{prop:new-value-spectrum},
$g(x)\bigl(P_i(T)+Q(T)\bigr)=g(x)\,\nu(T\cup\{i\})=1-j/2^{m-1}$, where
$m=n-1-|T|$ and $j$ is the number of completions of $x_{T\cup\{i\}}$
that change the classification. The polynomial $\Phi_m$ is $1$ at
$j=0$ and $0$ at $j=1,\ldots,2^m$ (for example, $\Phi_0(t)=(1+t)/2$),
so it indicates exactly whether $T\cup\{i\}$ is a weak AXp.
Then the \emph{polynomial relevancy index} (PRI) is defined as
\begin{multline}
\mathrm{PRI}(i)=\\
\sum_{T\subseteq[n]\setminus\{i\}}
\Phi_{n-1-|T|}\!\left(
g(x)\bigl(P_i(T)+Q(T)\bigr)\right)
 P_i(T)^2.
\label{eq:polynomial-relevancy-index}
\end{multline}
This index is uniform in the sense that the summation ranges over every $T\subseteq[n]\setminus\{i\}$, and the polynomial applied to a term depends on $T$ only through its cardinality.
By the indicator property of $\Phi_m$,
\[
\mathrm{PRI}(i)=\sum_{S\ni i \,:\, S\text{ weak AXp}}
\bigl(\nu(S)-\nu(S\setminus\{i\})\bigr)^2.
\]
Thus, PRI adds, over the sufficient sets that contain~$i$, the squared
change in the conditional prediction when $i$ is removed. Each term
lies in $[0,1]$. PRI is not the first score that vanishes exactly on
irrelevant features~\cite{izza-aaai24}; it shows that the coefficients
that SHAP combines linearly suffice once they are combined
polynomially.
For example, for $f=z_1\wedge(z_2\vee z_3)$ at $u=(1,1,1)$ the AXps
are $\{1,2\}$ and $\{1,3\}$, and $\mathrm{PRI}(1)=3$ while
$\mathrm{PRI}(2)=\mathrm{PRI}(3)=1/4$: feature~$1$ occurs in every
AXp, whereas features $2$ and $3$ can replace each other.

\begin{theorem}\label{thm:polynomial-relevancy-index}
For every feature $i\in[n]$:
\[
\mathrm{PRI}(i)=0
\quad\text{ if and only if }\quad
 i\text{ is irrelevant}.
\]
\end{theorem}

\begin{example}\label{ex:pri-running}
Consider again the scenario from Example~\ref{ex:weak-axp-cancellation}.
The only AXp is
$\{1,2,3\}$, so the weak AXps are $\{1,2,3\}$ and $[4]$.
Only sets $T$ for which $T\cup\{i\}$ is a weak AXp contribute to
$\mathrm{PRI}(i)$.
For feature~$4$, the only such set is $T=\{1,2,3\}$. Hence we obtain that $\mathrm{PRI}(4)=0$ using the
coefficients from Example~\ref{ex:weak-axp-cancellation}:
\[
P_4(\{1,2,3\})=a_{\{4\}}+a_{\{1,2,3,4\}}
=-\frac12+\frac12=0.
\]
On the other hand, it can be shown that
\[
\mathrm{PRI}(1)=\mathrm{PRI}(2)=\mathrm{PRI}(3)
=\left(\frac12\right)^2+1^2=\frac54>0.
\]
The index is thus zero for the irrelevant feature~$4$ and positive for
the three relevant features.\hfill\qed
\end{example}

\paragraph{Computing PRI.}
If the classifier depends on a set $V$ of features, $\mathrm{PRI}(i)$
is $2^{n-|V|}$ times the sum of the same terms over
$T\subseteq V\setminus\{i\}$; a tree of depth $d$ tests at most
$2^d-1$ features, so PRI is tractable for shallow trees. As each term
lies in $[0,1]$ and takes polynomial time on trees and d-DNNF
circuits, $O(\varepsilon^{-2}\log(1/\delta))$ sampled sets estimate
the average term, $2^{-(n-1)}\,\mathrm{PRI}(i)$, within $\varepsilon$
with probability $1-\delta$; a zero estimate does not prove
irrelevance. Exact computation is \#P-hard for trees of unbounded
depth (Proposition~\ref{prop:pri-hardness}), although relevance stays polynomial
for them~\cite{huang2023necessity}.

\section{Conclusion}\label{sec:concluding-remarks}

This paper introduces a common spectral language for SHAP and formal
feature relevance. It explains their mismatch through the reweighting
of exact spectral cancellations, bounds the SHAP value of an
irrelevant feature through the structure of the classifier, and shows
both the limitations of linear indices and the expressive power
available beyond linearity.

Our results assume a uniform background. For product distributions
with full support, a biased Fourier basis preserves the spectral
identities and the degree bound for trees, but the constants of
Theorems~\ref{thm:decision-tree-gap} and~\ref{thm:forest-severity} and
the polynomials $\Phi_m$ must be adapted; correlated backgrounds
remain open. The conclusion of Theorem~\ref{thm:no-linear-relevance}
holds for SHAP under every background distribution, because SHAP
remains linear in the classifier.

Our bounds control the magnitude of the SHAP value of an irrelevant
feature, but not its rank among the relevant features. Which spectral
structures allow an irrelevant feature to outrank relevant ones, as in
Example~\ref{ex:kappa-shap-new-prelim}, is open. Boolean functions
studied in cryptography offer test families with controlled Walsh
spectra: correlation immunity removes low-level
coefficients~\cite{siegenthaler1984,xiaomassey,carletsarkar2002},
whereas bent functions have coefficients of equal magnitude at all
levels~\cite{carlet2021book}.

\smallskip\noindent\textbf{AI disclosure.}
Large language models assisted with literature search, drafting, and
verification scripts; the authors verified all results and take full
responsibility for the content.

\renewcommand{\thetheorem}{\thesection.\arabic{theorem}}
\renewcommand{\theequation}{\thesection.\arabic{equation}}
\setcounter{equation}{0}
\setcounter{theorem}{0}

\appendix
\section{Proofs and Intermediate Results}\label{app:proofs}

\subsection{Proof of Proposition~\ref{prop:new-value-spectrum}}\label{app:proof-value-spectrum}

Fix $S\subseteq[n]$. By definition,
\[
\nu(S)=\mathbb{E}[g(Y)\mid Y_S=x_S].
\]
Substituting the Walsh--Hadamard expansion from Equation~\eqref{eq:new-fourier-expansion} and using linearity of conditional expectation gives
\begin{align*}
\nu(S)
&=\mathbb{E}\!\left[\sum_{U\subseteq[n]}\hat g(U)\chi_U(Y)\,\middle|\,Y_S=x_S\right]\\
&=\sum_{U\subseteq[n]}\hat g(U)
  \mathbb{E}[\chi_U(Y)\mid Y_S=x_S].
\end{align*}
We evaluate the conditional expectation of each parity function. If $U\subseteq S$, every coordinate appearing in $\chi_U$ is fixed by $Y_S=x_S$. Hence $\chi_U(Y)=\chi_U(x)$ on the conditioning event, and
\[
\mathbb{E}[\chi_U(Y)\mid Y_S=x_S]=\chi_U(x).
\]
If $U\not\subseteq S$, choose $j\in U\setminus S$. Conditional on $Y_S=x_S$, the coordinates in $\bar S$ remain independent and uniform on $\{-1,1\}$. Since
\[
\chi_U(Y)=\chi_{U\cap S}(x)\prod_{k\in U\setminus S}Y_k,
\]
we obtain
\begin{align*}
\mathbb{E}[\chi_U(Y)\mid Y_S=x_S]
&=\chi_{U\cap S}(x)
  \mathbb{E}\!\left[\prod_{k\in U\setminus S}Y_k\right]\\
&=\chi_{U\cap S}(x)
  \prod_{k\in U\setminus S}\mathbb{E}[Y_k]=0,
\end{align*}
because a uniform sign has mean zero. Equivalently, each completion can be paired with the completion obtained by flipping coordinate $j$; the two parity values have opposite signs and cancel. Therefore only terms indexed by subsets of $S$ remain:
\[
\nu(S)=\sum_{U\subseteq S}\hat g(U)\chi_U(x)
      =\sum_{U\subseteq S}a_U.
\]

\subsection{Proof of Theorem~\ref{thm:new-axp-spectral}}\label{app:proof-axp-spectrum}

By Proposition~\ref{prop:new-value-spectrum},
$\nu(T)=\sum_{U\subseteq T}a_U$ and
$\nu([n])=\sum_{U\subseteq[n]}a_U$. Since fixing every feature leaves no averaging, $\nu([n])=g(x)$. Consequently,
\[
\nu(T)=g(x)
\quad\Longleftrightarrow\quad
\sum_{U\not\subseteq T}a_U=0.
\]
It remains to relate $\nu(T)=g(x)$ to the definition of a weak AXp. By definition,
\[
\nu(T)=\frac{1}{2^{|\bar T|}}
\sum_{y_{\bar T}\in\{-1,1\}^{|\bar T|}}g(x_T,y_{\bar T}).
\]
If $T$ is a weak AXp, every summand equals $g(x)$, and hence $\nu(T)=g(x)$. Conversely, suppose that $\nu(T)=g(x)$. The left-hand side is an average of values in $\{-1,1\}$ and $g(x)\in\{-1,1\}$ is an extreme point of this interval. Thus, the average can equal $g(x)$ only if every summand equals $g(x)$. Therefore $g(x_T,y_{\bar T})=g(x)$ for every completion $y_{\bar T}$, so $T$ is a weak AXp.

\subsection{Proof of Theorem~\ref{thm:new-spectral-shap}}\label{app:proof-spectral-shap}

\begin{lemma}\label{lem:new-shap-parity}
For $R\subseteq[n]$ with $|R|=r\geq1$,
\begin{align*}
    \SHAP_{\chi_R,x}(i)=
    \begin{cases}
        \chi_R(x)/r & \text{if }i\in R,\\
        0 & \text{if }i\notin R.
    \end{cases}
\end{align*}
\end{lemma}

\begin{proof}
Let $\nu_R$ be the value function induced by $\chi_R$. For every $S\subseteq[n]$,
\[
\nu_R(S)=\frac{1}{2^{|\bar S|}}
\sum_{y_{\bar S}\in\{-1,1\}^{|\bar S|}}\chi_R(x_S,y_{\bar S}).
\]
If $R\subseteq S$, all coordinates appearing in $\chi_R$ are fixed and $\nu_R(S)=\chi_R(x)$. If $R\not\subseteq S$, at least one coordinate appearing in $\chi_R$ is an independent uniform sign, so the average is zero. Hence
\[
\nu_R(S)=\chi_R(x)\mathbf{1}[R\subseteq S].
\]
If $i\notin R$, then $R\subseteq S\cup\{i\}$ if and only if $R\subseteq S$ for every $S\subseteq[n]\setminus\{i\}$. Every marginal contribution of $i$ is therefore zero, and $\SHAP_{\chi_R,x}(i)=0$.

Now suppose that $i\in R$. Since $R\not\subseteq S$ whenever $S\subseteq[n]\setminus\{i\}$,
\[
\nu_R(S\cup\{i\})-\nu_R(S)
=\chi_R(x)\mathbf{1}[R\setminus\{i\}\subseteq S].
\]
It follows that
\[
\SHAP_{\chi_R,x}(i)=\chi_R(x)
\sum_{\substack{S\subseteq[n]\setminus\{i\}\\R\setminus\{i\}\subseteq S}}
\frac{|S|!(n-|S|-1)!}{n!}.
\]
The coefficient in the sum is the probability that, in a uniformly random ordering of the features, the set of features preceding $i$ is exactly $S$. Thus, the sum is the probability that every feature in $R\setminus\{i\}$ precedes $i$. Among the $r$ features in $R$, all relative orders are equally likely, and this event occurs exactly when $i$ is last. Its probability is $1/r$, proving that $\SHAP_{\chi_R,x}(i)=\chi_R(x)/r$.
\end{proof}

\begin{proof}[Proof of Theorem \ref{thm:new-spectral-shap}]
SHAP is linear in the value function and hence in the classifier: for functions $h_1,h_2$ and a scalar $c$,
\begin{align*}
\SHAP_{h_1+h_2,x}(i)=\SHAP_{h_1,x}(i)+\SHAP_{h_2,x}(i),
\\
\SHAP_{c h_1,x}(i)=c\SHAP_{h_1,x}(i).
\end{align*}
Applying this to the Walsh--Hadamard expansion of $g$ gives
\[
\SHAP_{g,x}(i)=\sum_{U\subseteq[n]}\hat g(U)\SHAP_{\chi_U,x}(i).
\]
The constant term $U=\emptyset$ has zero marginal contribution.
For $U\ne\emptyset$, Lemma~\ref{lem:new-shap-parity} shows that
the summand vanishes if $i\notin U$ and equals
$\hat g(U)\chi_U(x)/|U|=a_U/|U|$ otherwise. Therefore
\[
\SHAP_{g,x}(i)=\sum_{U\subseteq[n] \,:\, i\in U}\frac{a_U}{|U|}.
\]
\end{proof}

\subsection{Proof of Theorem~\ref{thm:new-spectral-irrel}}\label{app:proof-spectral-irrel}

Fix $i\in[n]$ and $S\subseteq[n]\setminus\{i\}$. The signed coefficients outside $S$ decompose as
\begin{equation}
\sum_{U\not\subseteq S}a_U
=
\sum_{U\not\subseteq S\cup\{i\}}a_U
+
\sum_{\substack{U\subseteq S\cup\{i\}\,:\,i\in U}}a_U.
\label{eq:appendix-irrel-decomposition}
\end{equation}
Indeed, a set not contained in $S$ either is not contained in $S\cup\{i\}$ or is contained in $S\cup\{i\}$ and contains $i$.

Assume first that $i$ is irrelevant and that $S\cup\{i\}$ is a weak AXp. By Theorem~\ref{thm:new-axp-spectral}, the first sum on the right-hand side of Equation~\eqref{eq:appendix-irrel-decomposition} is zero. Moreover, every weak AXp contains an AXp. Since $i$ belongs to no AXp, an AXp contained in $S\cup\{i\}$ must be contained in $S$; hence $S$ is also a weak AXp. The sum on the left-hand side is therefore zero by Theorem~\ref{thm:new-axp-spectral}, which yields
\[
\sum_{\substack{U\subseteq S\cup\{i\}\,:\,i\in U}}a_U=0.
\]

Conversely, suppose that this cancellation holds whenever $S\cup\{i\}$ is a weak AXp. For such an $S$, the first sum on the right-hand side of Equation~\eqref{eq:appendix-irrel-decomposition} is zero by Theorem~\ref{thm:new-axp-spectral}; the assumed cancellation therefore implies $\sum_{U\not\subseteq S}a_U=0$. Another application of Theorem~\ref{thm:new-axp-spectral} shows that $S$ is a weak AXp. If $i$ were relevant, there would be an AXp $T$ containing $i$. Taking $S=T\setminus\{i\}$ would imply that $T\setminus\{i\}$ is a weak AXp, contradicting the minimality of $T$. Thus $i$ is irrelevant.

Finally, $[n]$ is always a weak AXp. Taking $S=[n]\setminus\{i\}$ in the characterization gives
$\sum_{U\subseteq[n] \,:\, i\in U}a_U=0$.

\subsection{Proof of Theorem~\ref{thm:gap}}\label{app:proof-gap}

Grouping the spectral SHAP formula by Fourier level and using the support assumption gives
\[
\SHAP_{g,x}(i)=\sum_{k=\ell}^{u}\frac{\tau_{i,k}}{k}.
\]
Since $i$ is irrelevant, Theorem~\ref{thm:new-spectral-irrel} gives the global cancellation identity $\sum_{k=\ell}^{u}\tau_{i,k}=0$. Let $M=\frac12(1/\ell+1/u)$, the midpoint between the largest and smallest SHAP weights occurring in the sum. Subtracting $M$ times the zero sum yields
\[
\SHAP_{g,x}(i)=\sum_{k=\ell}^{u}\tau_{i,k}\left(\frac1k-M\right).
\]
For every $k\in\{\ell,\ldots,u\}$, we have $1/u\leq1/k\leq1/\ell$, and therefore
\[
\left|\frac1k-M\right|
\leq\frac12\left(\frac1\ell-\frac1u\right).
\]
Applying the triangle inequality gives
\[
|\SHAP_{g,x}(i)|
\leq\frac12\left(\frac1\ell-\frac1u\right)
\sum_{k=\ell}^{u}|\tau_{i,k}|.
\]
Finally, suppose that $\tau_{i,k} = 0$ for every $k \neq r$. Applying the bound with $\ell = u = r$ gives $\SHAP_{g,x}(i) = 0$.

\subsection{Proof of Theorem~\ref{thm:decision-tree-gap}}\label{app:proof-decision-tree-gap}

We first establish the marginal bound used in the proof.

\begin{lemma}\label{lem:decision-tree-marginal}
Let $t\colon\{-1,1\}^n\to\{-1,1\}$, let
$x\in\{-1,1\}^n$, and let $A$ be a weak AXp for $x$.
Let $|A|=a$, and suppose that $i\notin A$.
For $S\subseteq[n]$, define
\[
\nu_{t,x}(S)=\mathbb{E}[t(Y)\mid Y_S=x_S].
\]
For $S\subseteq[n]\setminus\{i\}$, write $s=|S\cap A|$ and define
\[
\nu^{-}_{t,x}(S)=\mathbb{E}[t(Y)\mid Y_S=x_S,\,Y_i=-x_i].
\]
Then the marginal contribution
\begin{align*}
\Delta_i(S):=\nu_{t,x}(S\cup\{i\})-\nu_{t,x}(S)
\\
=\frac12\bigl(\nu_{t,x}(S\cup\{i\})-\nu^{-}_{t,x}(S)\bigr)
\end{align*}
satisfies
\[
|\Delta_i(S)|\leq 1-2^{-(a-s)}.
\]
In particular, $\Delta_i(S)=0$ when $s=a$.
\end{lemma}

\begin{proof}
Under either conditioning $Y_i=x_i$ or $Y_i=-x_i$, the event that the
$a-s$ free coordinates of $A$ take their values in $x$ has probability
$q=2^{-(a-s)}$. Since $A$ is a weak AXp, the value of $t$ on this event
is $t(x)$, independently of the value assigned to feature~$i$. Hence
\begin{align*}
\nu_{t,x}(S\cup\{i\})=qt(x)+(1-q)\nu'_1,
\\
\nu^{-}_{t,x}(S)=qt(x)+(1-q)\nu'_0,
\end{align*}
for some $\nu'_0,\nu'_1\in[-1,1]$. Therefore
\[
|\Delta_i(S)|
=\frac12(1-q)|\nu'_1-\nu'_0|
\leq 1-q
=1-2^{-(a-s)}.
\]
If $s=a$, then $q=1$, and the marginal is zero.
\end{proof}

For $a\geq0$, define
\[
\varphi(a)
:=\frac{1}{a+1}\sum_{s=0}^{a}\bigl(1-2^{-(a-s)}\bigr)
=1-\frac{2}{a+1}+\frac{2^{-a}}{a+1}.
\]
The Shapley weights describe the set $S$ of features preceding~$i$ in a
uniformly random ordering. For a fixed weak AXp $A$ of size~$a$ avoiding
$i$, the relative order of $A\cup\{i\}$ is uniform. Consequently,
$s=|S\cap A|$ takes each value in $\{0,\ldots,a\}$ with probability
$1/(a+1)$. By the triangle inequality and
Lemma~\ref{lem:decision-tree-marginal},
\begin{equation}\label{eq:decision-tree-window-bound}
|\SHAP_{t,x}(i)|
\leq \frac{1}{a+1}\sum_{s=0}^{a}\bigl(1-2^{-(a-s)}\bigr)
=\varphi(a).
\end{equation}
Moreover,
\[
\varphi(a+1)-\varphi(a)
=\frac{2^{-(a+1)}(2^{a+2}-a-3)}{(a+1)(a+2)}>0,
\]
so $\varphi$ is strictly increasing.

\begin{proof}[Proof of Theorem~\ref{thm:decision-tree-gap}]
The root-to-leaf path followed by~$x$ fixes at most~$d$ distinct
features and forces the classification, so the set of features tested
on this path is a weak AXp; denote this set by~$W$. Every weak AXp
contains an AXp, so choose an AXp $A\subseteq W$ and write $a=|A|\leq
d$. Since feature~$i$ is irrelevant, $i\notin A$.

\emph{Case $a\leq d-1$.}
Applying \eqref{eq:decision-tree-window-bound} to $A$ gives
\[
|\SHAP_{t,x}(i)|\leq\varphi(a)\leq\varphi(d-1)
=1-\frac{2(1-2^{-d})}{d},
\]
where the middle inequality follows from the monotonicity of
$\varphi$.

\emph{Case $a=d$.}
Since $A\subseteq W$ and $|W|\leq d$, we have $A=W$. Thus, $A$
consists exactly of the $d$ distinct features tested on the path
followed by~$x$. In particular, that path has length~$d$.
List its features in path order as $A_1,\ldots,A_d$. Since the tree has
depth~$d$, both children of the node testing $A_d$ are leaves; an
internal child would produce a path of length greater than~$d$.

Let $B=A\setminus\{A_d\}$ and fix $S\subseteq[n]\setminus\{i\}$.
Condition on $Y_S=x_S$ and pair completions that differ only at
$i$. With probability $2^{-|B\setminus S|}$, the features in $B$
agree with $x$. Both members of such a pair reach the last test
and take the same branch, since $A_d\ne i$. The two outputs thus
agree even though $B$ need not force a particular label. In all
other pairs the outputs differ by at most $2$. The marginal is
half the expected difference between paired outputs, so
\[
|\Delta_i(S)|\leq 1-2^{-|B\setminus S|}.
\]
Here $|B|=d-1$. The same random-order argument as in
Equation~\eqref{eq:decision-tree-window-bound} makes $|B\cap S|$
uniform on $\{0,\ldots,d-1\}$. Averaging gives
$|\SHAP_{t,x}(i)|\leq\varphi(d-1)$, as required.

It remains to prove sharpness. For $d\geq2$, consider the Boolean
classifier
\[
f(z)=z_1\vee(\neg z_2\wedge\cdots\wedge\neg z_d)
\]
at the all-zero instance $u$, and let $t$ be its sign representation at
$x=\sigma(u)$. There is a depth-$d$ decision tree for $f$: test $z_1$
first and, on the branch $z_1=0$, test $z_2,\ldots,z_d$ successively.
Conversely, the multilinear polynomial of $f$ is
\[
z_1+(1-z_1)\prod_{j=2}^{d}(1-z_j),
\]
which has degree~$d$. Since the degree of a function computed by a
decision tree is at most the depth of the tree, the minimum tree depth
is exactly~$d$.

At $u$, the set $\{2,\ldots,d\}$ forces the output to be~$1$ and is
minimal. Any set omitting some $j\in\{2,\ldots,d\}$ admits a completion
with $z_1=0$ and $z_j=1$ for which the output is~$0$. Hence
$\{2,\ldots,d\}$ is the unique AXp, and feature~$1$ is irrelevant.
For a feature subset $S\subseteq[d]\setminus\{1\}$, let
$s=|S\cap\{2,\ldots,d\}|$ and
$q=2^{-(d-1-s)}$. With feature~$1$ fixed to its value $u_1=0$, the
conditional mean of $f$ is $q$, whereas without fixing feature~$1$ it
is $(1+q)/2$. Thus the Boolean marginal of feature~$1$ is
$-(1-q)/2$. Since $\SHAP_{t,x}(1)=-2\SHAP_{f,u}(1)$, the corresponding
sign marginal is $1-q$. Averaging over the uniformly distributed
values $s=0,\ldots,d-1$ gives
\begin{align*}
|\SHAP_{t,x}(1)|
&=\frac1d\sum_{s=0}^{d-1}\bigl(1-2^{-(d-1-s)}\bigr)\\
&=\varphi(d-1)\\
&=1-\frac{2(1-2^{-d})}{d}.
\end{align*}
Therefore the bound is attained. Adding dummy features leaves the tree
depth, the irrelevance of feature~$1$, and its SHAP value unchanged, so
the bound is tight for every $n\geq d$.
\end{proof}

\subsection{Proof of Theorem~\ref{thm:forest-severity}}\label{app:proof-forest-severity}

We first record the certificate bound used in the proof. This is the general committee result underlying Theorem~\ref{thm:forest-severity}.

\begin{lemma}\label{lem:ensemble-committee}
Let $h\colon\{-1,1\}^n\to\{-1,1\}$ be defined by
$h=\rho(t_1,\ldots,t_k)$, where each base classifier $t_j$ is computed by
a decision tree of depth at most~$d$, and let
$x\in\{-1,1\}^n$. Call a set $B\subseteq[k]$ a \emph{forcing
committee} at~$x$ if fixing the outputs of the classifiers $t_j$ with
$j\in B$ to their values at~$x$ determines the value of~$\rho$. Let $a$
be the smallest number of distinct features tested on the paths
followed by~$x$ in the trees of a forcing committee. Then, for every
feature $i\in[n]$ that is irrelevant for~$x$,
\[
|\SHAP_{h,x}(i)|\leq\varphi(a).
\]
Moreover, $a\leq kd$ for every combination rule~$\rho$, and $a\leq d(k+1)/2$ when $\rho$ is the majority rule on an odd number~$k$ of votes.
\end{lemma}

\begin{proof}
Fix a forcing committee $B$ attaining~$a$, and let $W$ be the union of the features tested on the root-to-leaf paths followed by~$x$ in the trees of~$B$. Fixing the features in the path followed by~$x$ in a tree forces that tree's output: every input agreeing with~$x$ on those features follows the same path to the same leaf. Therefore, every input agreeing with~$x$ on~$W$ produces the votes $t_j(x)$ for all $j\in B$, and the definition of a forcing committee then forces the output $h(x)$. Thus, $W$ is a weak AXp and $|W|=a$.

Every weak AXp contains an AXp. Let $A\subseteq W$ be an AXp. Since feature~$i$ is irrelevant for~$x$, it belongs to no AXp, so $i\notin A$ and $|A|\leq a$. Applying Equation~\ref{eq:decision-tree-window-bound} to $h$ and using the monotonicity of~$\varphi$ give
\[
|\SHAP_{h,x}(i)|\leq\varphi(|A|)\leq\varphi(a).
\]
Forcing committees always exist: taking $B=[k]$ fixes every input of~$\rho$, and each path tests at most~$d$ features, so $a\leq kd$. If $\rho$ is majority vote and $k$ is odd, at least $(k+1)/2$ trees agree with $h(x)$ at~$x$. Fixing the outputs of any such $(k+1)/2$ trees determines the majority regardless of the remaining votes. Their paths test at most $d(k+1)/2$ distinct features, which proves the second bound.
\end{proof}

\begin{proof}[Proof of Theorem~\ref{thm:forest-severity}]
Applying Lemma~\ref{lem:ensemble-committee} to the majority rule gives a forcing committee whose paths contain at most $d(k+1)/2$ distinct features. Therefore,
\[
|\SHAP_{h,x}(i)|
\leq \varphi(a)
\leq \varphi\!\left(d\,\frac{k+1}{2}\right),
\]
as claimed.
\end{proof}

\subsection{Proof of Corollary~\ref{cor:relevance-certificate}}\label{app:proof-relevance-certificate}

Both statements are contrapositives. If $i$ were irrelevant for~$x$,
Theorem~\ref{thm:decision-tree-gap} would give
$|\SHAP_{t,x}(i)|\leq 1-2(1-2^{-d})/d$, and
Theorem~\ref{thm:forest-severity} would give the corresponding bound
for~$h$. A SHAP value whose magnitude exceeds the bound therefore
certifies that $i$ is relevant for~$x$.

\subsection{Proofs of the Linear Spectral Decompositions}
\label{app:proof-linear-decompositions}

We first record the identity shared by all four decompositions. For
every $S\subseteq[n]\setminus\{i\}$, Proposition~\ref{prop:new-value-spectrum}
gives
\begin{align}
\nu(S\cup\{i\})-\nu(S)
&=
\sum_{\substack{U\subseteq S\cup\{i\}\\i\in U}}a_U \notag\\
&=
\sum_{\substack{U\subseteq[n]\,:\,i\in U\\
U\setminus\{i\}\subseteq S}}a_U.
\label{eq:appendix-marginal-spectrum}
\end{align}

\paragraph{Banzhaf value.}
The following argument reformulates in our terminology the
Harsanyi-dividend proof established by
\citet{besner2020valuedividends}. For nonempty $U$, the coefficients $a_U$ are the
Harsanyi dividends of the normalized game $S\mapsto\nu(S)-\nu(\emptyset)$
by Proposition~\ref{prop:new-value-spectrum}. Subtracting the
constant leaves all marginal contributions unchanged.
Substituting Equation~\eqref{eq:appendix-marginal-spectrum} into the
definition of the Banzhaf value and exchanging the two finite sums
gives
\begin{align*}
\Bz(i)
&=\frac{1}{2^{n-1}}
\sum_{S\subseteq[n]\setminus\{i\}}
\sum_{\substack{U\subseteq[n]\,:\,i\in U\\
U\setminus\{i\}\subseteq S}}a_U\\
&=\sum_{U\subseteq[n]\,:\,i\in U}
\frac{a_U}{2^{n-1}}
\left|\left\{S\subseteq[n]\setminus\{i\}:
U\setminus\{i\}\subseteq S\right\}\right|.
\end{align*}
For a fixed $U$ containing~$i$, the remaining $n-|U|$ features can be
included in~$S$ arbitrarily. The cardinality in the last display is
therefore $2^{n-|U|}$, and hence
\[
\Bz(i)=
\sum_{U\subseteq[n]\,:\,i\in U}\frac{a_U}{2^{|U|-1}}.
\]

\paragraph{Semivalues.}
Using Equation~\eqref{eq:appendix-marginal-spectrum} and exchanging
sums yields
\[
\psi(i)=
\sum_{U\subseteq[n]\,:\,i\in U}a_U
\sum_{\substack{S\subseteq[n]\setminus\{i\}\\
U\setminus\{i\}\subseteq S}}p_{|S|}.
\]
Fix $U$ with $|U|=k$ and fix a subset size $s$. A set $S$ of size~$s$
that contains $U\setminus\{i\}$ is obtained by choosing
$s-k+1$ additional features from the $n-k$ features outside~$U$.
Consequently, the coefficient of~$a_U$ is
\[
\sum_{s=k-1}^{n-1}
\binom{n-k}{s-k+1}p_s
=\alpha_k,
\]
which proves
\[
\psi(i)=
\sum_{U\subseteq[n]\,:\,i\in U}\alpha_{|U|}a_U.
\]

\paragraph{WeightedSHAP.}
With $\lambda_s$ fixed independently of $g$, the same calculation
applies after replacing the semivalue weight
$p_s$ by $\lambda_s/\binom{n-1}{s}$. Thus, a coefficient indexed by a
set $U$ of size~$k$ receives weight
\[
\sum_{s=k-1}^{n-1}
\lambda_s
\frac{\binom{n-k}{s-k+1}}{\binom{n-1}{s}}
=\omega_k,
\]
and therefore
\[
\mathrm{WShap}_{\lambda}(i)=
\sum_{U\subseteq[n]\,:\,i\in U}\omega_{|U|}a_U.
\]

\paragraph{Matching-score feature importance.}
Recall that $\operatorname{MS}(i)$ is the Shapley value associated
with $c_m(S)=(1+g(x)\nu(S))/2$. Its marginal contribution is
\[
c_m(S\cup\{i\})-c_m(S)
=\frac{g(x)}{2}
\bigl(\nu(S\cup\{i\})-\nu(S)\bigr).
\]
Linearity of the Shapley value and
Theorem~\ref{thm:new-spectral-shap} now give
\[
\operatorname{MS}(i)
=\frac{g(x)}{2}\SHAP(i)
=\frac{g(x)}{2}
\sum_{U\subseteq[n]\,:\,i\in U}\frac{a_U}{|U|}.
\]

\subsection{Proof of Theorem~\ref{thm:no-linear-relevance}}\label{app:proof-impossibility}

We first consider $n=2$, the instance $x=(1,1)$, and feature~$1$.
Define four sign functions by
\[
\begin{array}{c|cccc}
\toprule
y
& g_0(y)
& g_1(y)
& g_2(y)
& g_\star(y)\\
\midrule
(1,1)   & 1 &  1 &  1 &  1\\
(1,-1)  & 1 & -1 & -1 &  1\\
(-1,1)  & 1 &  1 &  1 &  1\\
(-1,-1) & 1 &  1 & -1 & -1\\
\bottomrule
\end{array}
\]
For $g_0$, the empty set is an AXp, so feature~$1$ is
irrelevant. For both $g_1$ and $g_2$, the unique AXp is
$\{2\}$, so feature~$1$ is again irrelevant. For $g_\star$,
the AXps are $\{1\}$ and $\{2\}$, so feature~$1$ is relevant.
All four functions satisfy $g(x)=1$, and pointwise
\[
g_\star=g_0-g_1+g_2.
\]
Recall that the functions $\{\chi_U:U\subseteq[2]\}$ form an orthonormal basis for the space of real-valued functions on $\{-1, 1\}^2$. Therefore, for every
$U\subseteq[2]$, we have
\[
a_{U,g_\star}(x)
=
a_{U,g_0}(x)-a_{U,g_1}(x)+a_{U,g_2}(x).
\]
The weights used to score feature~$1$ are the same for all four
functions, since $x$, the feature, and the observed label are fixed.
Consequently,
\[
\mathrm{J}_{g_\star,x}(1)
=
\mathrm{J}_{g_0,x}(1)
-
\mathrm{J}_{g_1,x}(1)
+
\mathrm{J}_{g_2,x}(1).
\]
If $\mathrm{J}$ vanished exactly for irrelevant features, the three terms on the
right-hand side would be zero, because feature~$1$ is irrelevant for
$g_0$, $g_1$, and $g_2$. Hence
\[
\mathrm{J}_{g_\star,x}(1)=0,
\]
contradicting the relevance of feature~$1$ for $g_\star$.

For $n>2$, extend all four functions by ignoring features
$3,\ldots,n$ and take $x=(1,\ldots,1)$. The same AXps and the same
pointwise identity remain valid, so the argument applies for every
$n\geq2$.

The argument allows the weights to depend on the classification
$g(x)$ because all four witness functions satisfy $g(x)=1$.

\subsection{Proof of Theorem~\ref{thm:polynomial-relevancy-index}}\label{app:proof-polynomial-relevancy-index}

Fix $T\subseteq[n]\setminus\{i\}$ and set $m=n-1-|T|$. By Proposition~\ref{prop:new-value-spectrum},
\[
Q(T)=\nu(T),
\qquad
P_i(T)+Q(T)=\nu(T\cup\{i\}),
\]
and hence
\[
P_i(T)=\nu(T\cup\{i\})-\nu(T)
=\sum_{U\subseteq T}a_{U\cup\{i\}}.
\]
There are $2^m$ completions of the coordinates outside $T\cup\{i\}$. Let $r_T$ be the number of these completions on which the classifier output differs from $g(x)$. Since the remaining outputs agree with~$g(x)$,
\[
g(x)\nu(T\cup\{i\})
=1-\frac{2r_T}{2^m}
=1-\frac{r_T}{2^{m-1}}.
\]
Therefore,
\begin{align*}
\Phi_m\!\left(g(x)\nu(T\cup\{i\})\right)
&=\prod_{r=1}^{2^m}
\left(1-\frac{2^{m-1}}{r}
\frac{r_T}{2^{m-1}}\right)\\
&=\prod_{r=1}^{2^m}\left(1-\frac{r_T}{r}\right).
\end{align*}
If $r_T=0$, this product equals~$1$. If $1\leq r_T\leq2^m$, the factor indexed by $r=r_T$ is zero. Consequently,
\[
\Phi_m\!\left(g(x)(P_i(T)+Q(T))\right)
=\mathbf{1}[T\cup\{i\}\text{ is a weak AXp}].
\]
Substituting this identity into the definition of the index yields
\[
\mathrm{PRI}(i)
=\sum_{\substack{T\subseteq[n]\setminus\{i\}\\
T\cup\{i\}\text{ is a weak AXp}}}P_i(T)^2.
\]
This expression is nonnegative. It vanishes exactly when $P_i(T)=0$ for every $T$ such that $T\cup\{i\}$ is a weak AXp. By the definition of $P_i(T)$, this condition is
\[
\sum_{U\subseteq T}a_{U\cup\{i\}}=0
\]
for every such~$T$, which is precisely the cancellation condition in Theorem~\ref{thm:new-spectral-irrel}. Hence $\mathrm{PRI}(i)=0$ if and only if feature~$i$ is irrelevant.

Finally, $g(x)=\sum_{U\subseteq[n]}a_U$, so $g(x)$, $P_i(T)$, and $Q(T)$ are linear forms in the signed coefficients. Moreover, $\Phi_m$ is a polynomial whose choice depends on~$T$ only through $m=n-1-|T|$. Thus, every summand and therefore $\mathrm{PRI}(i)$ is a polynomial in $(a_U)_{U\subseteq[n]}$, and the same cardinality-dependent rule is applied uniformly to every~$T$.

\subsection{Computing the Polynomial Relevancy Index}\label{app:computing-pri}

Fix $g$, $x$, and a feature~$i$. For $T\subseteq[n]\setminus\{i\}$,
write
\[
w_i(T)=\mathbf{1}[T\cup\{i\}\text{ is a weak AXp}]\,
\bigl(\nu(T\cup\{i\})-\nu(T)\bigr)^2.
\]
By the proof of Theorem~\ref{thm:polynomial-relevancy-index},
$\mathrm{PRI}(i)=\sum_{T\subseteq[n]\setminus\{i\}}w_i(T)$.

\begin{lemma}\label{lem:pri-term-range}
For every $T\subseteq[n]\setminus\{i\}$, we have $0\leq w_i(T)\leq1$.
Moreover, $w_i(T)>0$ if and only if $T\cup\{i\}$ is a weak AXp and $T$
is not.
\end{lemma}

\begin{proof}
If $T\cup\{i\}$ is not a weak AXp, the indicator gives $w_i(T)=0$.
Otherwise,
$\nu(T\cup\{i\})=g(x)$. Averaging over the value of feature~$i$ gives
$\nu(T)=\frac12\bigl(\nu(T\cup\{i\})+\nu^{-}\bigr)$, where
$\nu^{-}=\mathbb{E}[g(Y)\mid Y_T=x_T,\,Y_i=-x_i]\in[-1,1]$. Hence
\[
\nu(T\cup\{i\})-\nu(T)=\frac12\bigl(g(x)-\nu^{-}\bigr)\in[-1,1],
\]
which proves the bounds. The difference is zero if and only if
$\nu(T)=g(x)$, that is, if and only if $T$ is a weak AXp.
\end{proof}

\begin{proposition}\label{prop:pri-support}
Suppose that $g$ depends only on the features in $V\subseteq[n]$. If
$i\notin V$, then $\mathrm{PRI}(i)=0$. If $i\in V$, then
\[
\mathrm{PRI}(i)=2^{\,n-|V|}\sum_{T\subseteq V\setminus\{i\}}w_i(T).
\]
\end{proposition}

\begin{proof}
Since $g$ does not depend on the features outside~$V$, we have
$\nu(S)=\nu(S\cap V)$ for every $S\subseteq[n]$, and $S$ is a weak AXp
if and only if $S\cap V$ is. If $i\notin V$, then
$\nu(T\cup\{i\})=\nu(T)$ for every~$T$, so every term vanishes. If
$i\in V$, then $w_i(T)=w_i(T\cap V)$ for every
$T\subseteq[n]\setminus\{i\}$, and every $T'\subseteq V\setminus\{i\}$
equals $T\cap V$ for exactly $2^{\,n-|V|}$ sets
$T\subseteq[n]\setminus\{i\}$.
\end{proof}

A tree of depth $d$ tests at most $2^d-1$ distinct features.
Taking these as $V$ in Proposition~\ref{prop:pri-support} gives
zero immediately for $i\notin V$. For $i\in V$ there are
$2^{|V|-1}\leq 2^{2^d-2}$ terms to evaluate. To compute $\nu(S)$,
follow the prescribed branch at a fixed feature and average the
two child values at a free feature, starting from the leaf labels.
A repeated test on a path follows the branch already determined
by the earlier test. This takes a linear number of arithmetic
operations in the tree size.

For a Boolean classifier in deterministic decomposable negation
normal form (d-DNNF), let $M_S$ count the satisfying completions
after fixing the bits in $S$ to their values in $u=\sigma^{-1}(x)$.
Count assignments to \emph{all} $n-|S|$ free bits, including those
absent from the restricted circuit. By the sign convention of
Section~\ref{sec:new-prelim-sign},
\[
\nu(S)=1-2M_S/2^{n-|S|}.
\]
Conditioning and model counting take polynomial time on
d-DNNFs~\cite{darwiche2002compilation}. For both representations,
testing $\nu(T\cup\{i\})=g(x)$ evaluates the indicator in $w_i(T)$.
The conditional means are dyadic rationals with $O(n)$ bits, so
each term can be computed exactly in polynomial time.

\begin{proposition}\label{prop:pri-sampling}
Let $T_1,\ldots,T_N$ be independent and uniformly distributed subsets
of $[n]\setminus\{i\}$, and let
$\widehat p=\frac1N\sum_{j=1}^{N}w_i(T_j)$. Then
$\mathbb{E}[\widehat p]=2^{-(n-1)}\,\mathrm{PRI}(i)$ and, for every
$\varepsilon>0$,
\[
\Pr\Bigl[\bigl|\widehat p-2^{-(n-1)}\,\mathrm{PRI}(i)\bigr|
\geq\varepsilon\Bigr]\leq 2e^{-2N\varepsilon^2}.
\]
For $0<\delta<1$, taking $N\geq\ln(2/\delta)/(2\varepsilon^2)$ gives
additive error less than~$\varepsilon$ with probability at least
$1-\delta$.
\end{proposition}

\begin{proof}
The expectation of $w_i(T_1)$ is the average of $w_i$ over the
$2^{n-1}$ subsets of $[n]\setminus\{i\}$, which is
$2^{-(n-1)}\,\mathrm{PRI}(i)$. The variables $w_i(T_j)$ are independent because the
$T_j$ are independent, and lie in $[0,1]$ by
Lemma~\ref{lem:pri-term-range}. The claim follows from
Hoeffding's inequality~\cite{hoeffding1963}.
\end{proof}

A zero estimate does not prove irrelevance, because a relevant feature
can have few positive terms.

\paragraph{Zero test and hardness.}
By Theorem~\ref{thm:polynomial-relevancy-index}, testing
$\mathrm{PRI}(i)=0$ amounts to deciding whether $i$ is irrelevant.
For decision trees this takes polynomial time
\citep[Proposition~4]{huang2023necessity}. For unbounded depth, we now show that computing the exact
value is \#P-hard.

\begin{proposition}\label{prop:pri-hardness}
The following problem is \#P-hard: given a decision tree, an instance,
and a feature~$i$, compute $\mathrm{PRI}(i)$.
\end{proposition}

\begin{proof}
We reduce from the problem of counting the vertex covers of a graph.
This problem is \#P-complete, because the vertex covers of a graph are
the satisfying assignments of the monotone 2-CNF formula that has one
clause $z_k\vee z_l$ for each edge
$\{k,l\}$~\cite{valiant1979enumeration}.

Let $G$ be a simple undirected graph with vertex set $[n]$ and edge set~$E$. We define a
decision tree $t_G$ over the Boolean features $z_1,\ldots,z_{n+1}$.
The root tests $z_{n+1}$: if $z_{n+1}=1$, the tree outputs~$1$;
otherwise, it continues with the subtree~$t_1$. For $k\in[n]$, the
subtree $t_k$ tests $z_k$. If $z_k=0$, it continues with $t_{k+1}$,
where $t_{n+1}$ is a leaf with label~$0$. If $z_k=1$, it tests the
features $z_l$ of the neighbors $l>k$ of~$k$ in increasing order,
outputs~$1$ at the first of them with $z_l=1$, and outputs~$0$ if there
is none. The tree $t_G$ has $1+n+|E|$ internal nodes, and no path tests
a feature twice.

Let $u$ be the all-zero instance, so that $t_G(u)=0$, and let
$T\subseteq[n]$. We claim that $T\cup\{n+1\}$ is a weak AXp for~$u$ if
and only if $T$ is a vertex cover of~$G$. Consider an instance $z$ with
$z_{n+1}=0$ and $z_j=0$ for every $j\in T$. If $t_G(z)=1$, then the path
of~$z$ takes the $1$-branch of some subtree $t_k$, so $z_k=1$, and ends
at the test of a feature $z_l$ with $z_l=1$, where $l>k$ is a neighbor
of~$k$. Then $k,l\notin T$, so $T$ does not cover the edge $\{k,l\}$.
Hence, if $T$ is a vertex cover, then $t_G(z)=0$ for every such
instance. Conversely, if $T$ does not cover an edge $\{k,l\}$ with
$k<l$, let $z$ be the instance whose only nonzero features are $z_k$
and~$z_l$. It agrees with $u$ on $T\cup\{n+1\}$, its path reaches $t_k$,
and it is classified~$1$ at the test of~$z_l$.

Finally, let $g$ and $x$ be the sign function and the instance
associated with $t_G$ and~$u$, and let $T$ be a vertex cover. Every
instance with $z_{n+1}=1$ is classified~$1$, so the quantity $\nu^{-}$
in the proof of Lemma~\ref{lem:pri-term-range}, for $i=n+1$, equals
$-g(x)$. That proof then gives $\nu(T\cup\{n+1\})-\nu(T)=g(x)$, and
therefore $w_{n+1}(T)=1$. If $T$ is not a vertex cover, then
$w_{n+1}(T)=0$. Consequently, $\mathrm{PRI}(n+1)$ is the number of
vertex covers of~$G$. Since $t_G$ is computed from $G$ in polynomial
time, the claim follows.
\end{proof}

\section{Empirical Study}\label{app:empirical}

We detail the study summarized in Section~\ref{sec:certificate-empirical}.
We measure how often SHAP disagrees with formal relevance on trained
models and how often the bounds certify relevance.

\subsection{Data}

We use ten public binary-classification datasets: nine from the PMLB
collection of UCI benchmarks and the breast cancer dataset distributed
with scikit-learn (Table~\ref{tab:app-datasets}). We encode two distinct values with one bit and three to
twelve distinct values with one indicator per value. For columns
with more than twelve distinct values, we use a single indicator for
values above the median. We discard constant columns. We excluded spect from the main study. In the
$16$-feature pilot (seed $0$), its trees at depth limits $2$ and $3$
were constant. The tree at depth limit $4$ was nonconstant.

\begin{table}[t]
\centering
{\small
\setlength{\tabcolsep}{4pt}
\begin{tabular}{@{}lrrl@{}}
\toprule
Dataset & Rows & Features & Label \\
\midrule
adult & 48{,}842 & 37 & income above 50K \\
mushroom & 8{,}124 & 111 & poisonous \\
breast cancer & 569 & 30 & diagnosis \\
kr-vs-kp & 3{,}196 & 38 & white can win \\
spambase & 4{,}601 & 57 & spam \\
tic-tac-toe & 958 & 27 & x wins \\
monk1 & 556 & 15 & rule-defined \\
monk2 & 601 & 15 & rule-defined \\
monk3 & 554 & 15 & rule-defined \\
hepatitis & 155 & 39 & die \\
\bottomrule
\end{tabular}}
\caption{The ten datasets after binarization (number of binary features). monk3 carries label noise.}
\label{tab:app-datasets}
\end{table}

In the \emph{sweeps}, we retain the $16$, $20$, or $22$ binary
features with the largest mutual information with the label and
evaluate the fitted model on its full truth table. We keep all $15$
features of each MONK dataset. In the \emph{full-feature runs}, we
retain all binary features ($15$ to $111$) and exploit tree structure
or the small number of features tested by a vote.

\subsection{Models}

All models are trained with scikit-learn (version 1.3) on a stratified
70/30 train/test split, with default settings except those named here.
\begin{itemize}
\item \emph{Decision trees}: maximum depth $2$, $3$, $4$, $5$, $6$, and
  $8$ on all ten datasets; depth $10$, $12$, and unlimited on adult,
  mushroom, breast cancer, and kr-vs-kp; depth $2$ to $16$ on all
  features ($644$ fitted trees, $637$ nonconstant). A tree may stop before its nominal depth;
  the bound of Theorem~\ref{thm:decision-tree-gap} is always taken at
  the depth actually reached.
\item \emph{Majority votes}: $k$ trees of maximum depth $d$ trained as a
  random forest (bootstrap samples, square-root feature subsampling)
  and read by hard majority vote with $k$ odd, which is exactly the
  model of Theorem~\ref{thm:forest-severity}; the bound is taken with
  the deepest of the $k$ trees. On all ten datasets we use
  $k=3,5$ at depths $2,3,4$ and $k=7$ at depth $3$.
  On the first four datasets we also use $k=9,11,15$ at depths $2,3$.
\item \emph{Random forests}: $100$ trees of unlimited depth with
  scikit-learn's own (soft) prediction, denoted RF100. This model is
  outside the scope of Theorems~\ref{thm:decision-tree-gap}
  and~\ref{thm:forest-severity}. We also trained $100$ boosted trees of
  depth $3$ (GBM100), logistic regression (LogReg), and a one-hidden-layer
  network with $32$ units (MLP32). The iteration limits are
  $2{,}000$ for LogReg and $800$ for MLP32. We report the results in
  Table~\ref{tab:app-results} for comparison.
\end{itemize}
We explain up to $100$ distinct test instances sampled at random
per model. In the main sweeps we use five seeds on the first four datasets (ten at $16$ features)
and three on the remaining six. Only the first four datasets
use $22$ features. For trees with depth limits above $8$ or no
limit and votes with $k\geq9$, the sweeps use three seeds and
both $16$ and $20$ features. For full-feature trees, seeds $0$--$2$ cover
the first four datasets at depth limits $2,3,4,6,8,10,12$,
with at most $40$ test instances above depth limit $8$.
Seeds $3$--$9$ cover all ten datasets and add depth limit $16$.
Full-feature votes use seeds $0$--$2$ on the eight datasets other
than spambase and hepatitis. They use the seven vote configurations
common to all ten datasets in the sweeps, plus $(k,d)=(9,2)$ and
$(11,2)$. The seed determines the split, the fitted model, and the
instance sample. We exclude constant models. Counting each test
instance separately for each fitted model gives $260{,}587$
explanations, of which $183{,}559$ are in
the sweeps, $59{,}228$ are for full-feature trees, and $17{,}800$
are for full-feature votes.

\subsection{Quantities and exactness}

We use the sign scale of Section~\ref{sec:prelim}. In the sweeps,
an integer Walsh--Hadamard transform of the truth table gives
$2^n\hat g(U)$ for every $U$. Clearing denominators in the spectral
formulas gives exact integer zero tests for SHAP and Banzhaf.
We also compute SHAP directly by summing marginal contributions
with the Shapley weights over all predecessor sets. The maximum absolute
difference across the sweeps was below $4\times10^{-15}$.

Integer sums over completions determine exactly which sets are
sufficient and hence which features are relevant. We evaluate
$\mathrm{PRI}$ by summing all terms in Appendix~\ref{app:computing-pri}
and compare its normalized value with Monte Carlo estimates from
$100$, $1{,}000$, and $10{,}000$ sampled subsets. We use floating
point for numerical sums of squared marginals, ratios, and rank
correlations.

For full-feature trees, we obtain the level masses by summing the
contributions of the leaf paths, each a conjunction of tests. A set
is sufficient exactly when it blocks every path to an opposite
label. For each such path, collect the features whose tests disagree
with the instance. The sufficient sets must meet all these sets of
disagreements. A feature is relevant exactly when it occurs in an
inclusion-minimal disagreement set. Indeed, if it occurs in such a
set $D$, fixing every feature outside $D$ leaves that path possible,
but additionally fixing this feature blocks every opposite path
because no disagreement set is a proper subset of $D$.
Conversely, removing a relevant feature from an AXp leaves an
opposite path unblocked, and any minimal disagreement set contained
in that path's disagreement set must contain the removed feature.
We estimate normalized $\mathrm{PRI}$ on these trees with $1{,}000$
draws for seeds $0$--$2$ and $4{,}000$ for seeds $3$--$9$.

A full-feature vote tests at most $k(2^d-1)$ distinct features.
For $192$ of $216$ ensembles this number is at most $22$, so we
use a truth table over the tested features and apply
Proposition~\ref{prop:pri-support}. We skip the other $24$ and
exclude $14$ constant votes among the $192$. In validation on
$16$ features, the tree and vote methods agreed with the full
truth-table calculation on relevance and SHAP zero tests.

\subsection{Metrics}

\emph{Features the model uses} are those with nonzero Fourier mass.
Unused features are irrelevant and have zero SHAP. We exclude
them from the feature counts in Table~\ref{tab:app-results}.
The \emph{base rate} is the share of used features that are irrelevant
at the explained instance. Among these used irrelevant features we
report the shares with nonzero SHAP and with $|\SHAP|>0.1$.
\emph{Reversal} is the share of instances where an irrelevant
feature has larger $|\SHAP|$ than some relevant feature.
\emph{Certified} is the share of relevant features whose magnitude
exceeds the applicable bound in Corollary~\ref{cor:relevance-certificate}.
For reversals and certification we require a difference greater than
$10^{-12}$. We pool counts across available datasets, feature counts,
and seeds within each sweep configuration unless stated otherwise.

\subsection{Results}

\begin{table*}[t]
\centering
{\small
\begin{tabular}{@{}lccccc@{}}
\toprule
Model & Base rate & Nonzero & $|\SHAP|>0.1$ & Reversal & Certified \\
\midrule
Tree, $d=2$ & 22 & 100 & 100 & 0 & 66 \\
Tree, $d=3$ & 29 & 99 & 64 & 7 & 49 \\
Tree, $d=4$ & 36 & 98 & 46 & 44 & 16 \\
Tree, $d=5$ & 41 & 98 & 23 & 54 & 10 \\
Tree, $d=6$ & 45 & 99 & 14 & 70 & 4 \\
Tree, $d=8$ & 44 & 98 & 9 & 82 & 2 \\
Tree, $d=10$, $12$, unlimited & 40--41 & 99--100 & 8 & 76--79 & 2 \\
Vote $(3,2)$ & 32 & 98 & 55 & 18 & 16 \\
Vote $(5,2)$ & 34 & 99 & 38 & 36 & 6 \\
Votes $(3,3)$, $(5,3)$, $(7,3)$ & 36--37 & 99--100 & 19--27 & 56, 73, 82 & 3, 1, 0.7 \\
Votes $(3,4)$, $(5,4)$ & 36 & 100 & 15--19 & 83, 88 & 0.5, 0.4 \\
Votes of 9--15 trees, $d=2$ & 34--35 & 99--100 & 22--27 & 61--70 & 0.6--1.2 \\
Votes of 9--15 trees, $d=3$ & 35 & 100 & 14--16 & 87--89 & 0.1--0.2 \\
RF100 & 15 & 100 & 16 & 54 & -- \\
GBM100 & 32 & 100 & 19 & 83 & -- \\
LogReg & 42 & 100 & 29 & 93 & -- \\
MLP32 & 32 & 100 & 42 & 92 & -- \\
\bottomrule
\end{tabular}}
\caption{Results in \% across ten datasets. Trees with depth limits above $8$ or no limit and votes with $k\geq9$ use only adult, mushroom, breast cancer, and kr-vs-kp. Base rate: used features that are irrelevant at the explained instance. Nonzero and $|\SHAP|>0.1$: shares of those. Reversal: instances where an irrelevant feature outranks a relevant one. Certified: relevant features above the bound of Corollary~\ref{cor:relevance-certificate}. A vote $(k,d)$ has $k$ trees of depth at most~$d$. A dash means that neither certificate applies.}
\label{tab:app-results}
\end{table*}

\paragraph{Disagreement is the normal case.}
Table~\ref{tab:app-results} gives the main numbers. Among the features
a model uses, $22$--$45\%$ (trees), $32$--$37\%$ (votes), and
$15$--$42\%$ (other models) are irrelevant at the explained instance,
and $98$--$100\%$ of them receive a nonzero SHAP value, for every model
class. Among features with nonzero SHAP, $77\%$ are relevant
at depth~$2$ and $56\%$ at depth~$8$, close to the prevalence of
relevance among used features. At depth~$2$,
every used irrelevant feature has $|\SHAP|=1/4$ exactly, the bound of
Theorem~\ref{thm:decision-tree-gap}, yet never strictly outranks a
relevant feature. Rankings fail with depth and ensemble size: no
reversal at depth~$2$, $44\%$ of the instances at depth~$4$, $82\%$ at
depth~$8$; for votes from $18\%$ for three trees of depth~$2$ to
$89\%$ for fifteen trees of depth~$3$; $54\%$ for RF100 and
$83$--$93\%$ for the other models. The feature ranked first by $|\SHAP|$ had nonzero SHAP
and was irrelevant on $7.0\%$ of instances for depth-$4$ trees
and $6.7\%$ for RF100. This statistic uses the first maximizer
returned by NumPy's default sort, so ties can affect it. Per dataset, the reversal rate at depth~$4$ ranges from
$10\%$ to $69\%$ and at depth~$8$ from $46\%$ to $95\%$. In the ten-dataset full-feature run (seeds $3$--$9$),
the corresponding tree reversal rates are $0\%$, $14\%$, $42\%$, $65\%$, $76\%$, and
$75$--$77\%$ at depths $2$, $3$, $4$, $6$, $8$, and $10$ or more.

\paragraph{Tightness of the tree bound.}
Table~\ref{tab:app-tightness} reports, per dataset, the largest
$|\SHAP|$ of an irrelevant feature divided by the bound of
Theorem~\ref{thm:decision-tree-gap}, over the sweeps and full-feature runs for each
training depth limit. The bound is attained at depth~$2$ on eight
datasets, at depth~$3$ on four and at depth~$4$ on two (kr-vs-kp and
monk1). At depth limits $6$ and $8$, the entries range from $32\%$ to
$92\%$ of the bound. A zero at depth~$2$ indicates that no used
irrelevant feature was observed. Majority votes reach $63$--$87\%$
of the bound of Theorem~\ref{thm:forest-severity} across sweep
configurations. The largest ratio, $0.867$ for three trees of
depth~$2$, is the observed maximum $17/32$ divided by the vote
bound $49/80$.

\begin{table}[t]
\centering
{\small
\setlength{\tabcolsep}{4pt}
\begin{tabular}{@{}lccccc@{}}
\toprule
Dataset & $d=2$ & $d=3$ & $d=4$ & $d=6$ & $d=8$ \\
Bound & 0.25 & 0.42 & 0.53 & 0.67 & 0.75 \\
\midrule
adult & 1.00 & 0.80 & 0.94 & 0.62 & 0.51 \\
breast cancer & 1.00 & 1.00 & 0.63 & 0.48 & 0.54 \\
kr-vs-kp & 1.00 & 1.00 & 1.00 & 0.92 & 0.91 \\
mushroom & 1.00 & 0.80 & 0.75 & 0.60 & 0.62 \\
monk1 & 0.00 & 1.00 & 1.00 & 0.83 & 0.81 \\
monk2 & 0.00 & 0.80 & 0.65 & 0.42 & 0.32 \\
monk3 & 1.00 & 0.60 & 0.69 & 0.54 & 0.74 \\
hepatitis & 1.00 & 1.00 & 0.75 & 0.64 & 0.57 \\
spambase & 1.00 & 0.60 & 0.61 & 0.60 & 0.52 \\
tic-tac-toe & 1.00 & 0.80 & 0.47 & 0.43 & 0.46 \\
\bottomrule
\end{tabular}}
\caption{Largest $|\SHAP|$ of an irrelevant feature, divided by the bound of Theorem~\ref{thm:decision-tree-gap} (second row, sign scale), across both feature regimes. Columns give training depth limits.
We evaluate the bound for each tree at its actual depth.}
\label{tab:app-tightness}
\end{table}

\paragraph{The certificate.}
Read contrapositively (Corollary~\ref{cor:relevance-certificate}),
``$|\SHAP|$ above the bound'' is never wrong and covers $66\%$ of the
relevant features at depth~$2$, $49\%$ at depth~$3$, $16\%$ at
depth~$4$, $10\%$ at depth~$5$, $4\%$ at depth~$6$, and about $2\%$ from
depth~$8$ on; for votes, $16\%$ for three trees of depth~$2$, $6\%$
for five, at most $3.4\%$ for the other small votes, and at most
$1.2\%$ for nine or more trees. Among irrelevant features with nonzero SHAP, we divide
the bound in Theorem~\ref{thm:gap} by the tree bound for each pair.
The reciprocal of the median ratio gives an improvement
factor of $1.25$ at depth~$3$, $2.8$ at depth~$4$, $3.3$ at depth~$5$,
$4.3$ at depth~$6$, $5.6$ at depth~$8$, and $6.5$--$6.9$ beyond.

\paragraph{Comparison with Banzhaf values.}
Among used irrelevant features, the shares with nonzero Banzhaf and
nonzero SHAP differ by less than $0.03$ percentage points in each
model configuration after pooling datasets and seeds. At depth~$8$ the maximum magnitude is $0.78$ for
Banzhaf and $0.68$ for SHAP. Of the $3{,}349{,}040$ sweep
(instance, feature) pairs, the two exact zero tests disagree on $275$,
$48$ of them on irrelevant features.

\paragraph{PRI.}
$\mathrm{PRI}$ is exactly $0$ on every irrelevant feature, by
Theorem~\ref{thm:polynomial-relevancy-index}. For each instance we
compute Spearman's rank correlation over relevant features and report
the median over instances with at least three relevant features
and two nonconstant rankings. For $\mathrm{PRI}$ and
$|\SHAP|$, the medians in the sweeps range from $0.83$ to $0.95$ for
trees across depth settings, $0.87$ to $1.00$ for votes, and $0.70$ to
$1.00$ for the other models. For votes trained on all features, the
range is $0.78$ to $1.00$. The median correlation of $\mathrm{PRI}$
with the number of sufficient sets in which the feature is necessary
ranges from $0.95$ to $1.00$ in the sweeps.

Table~\ref{tab:app-mc} gives the mean absolute error of the
Monte Carlo estimator of $2^{-(n-1)}\mathrm{PRI}$
(Proposition~\ref{prop:pri-sampling}) over relevant features.
Every summand vanishes for irrelevant features, so their estimates
are always zero. A relevant feature can also receive a zero estimate.
For the sampled estimates, the sweeps record absolute errors. A zero estimate has
absolute error equal to the true normalized score. The same error can also arise from an
estimate twice the true score, so this test gives an upper bound on
the miss rate. These are empirical bounds on the observed counts.
At $1{,}000$ draws the bound is below $0.1\%$ for trees
through depth~$6$, at most $1.1\%$ at depth~$8$ and at most $3.5\%$ for deeper
settings. It is at most $0.6\%$ for votes and $7.1\%$ for the other
models. At $10{,}000$ draws the corresponding upper bounds are
$0.4\%$ for trees, $0.02\%$ for votes and $1.3\%$ for the other models.
For full-feature trees we recorded the estimates themselves.
At $4{,}000$ draws, the miss rate is $0$ at depths $2$--$4$,
$0.2\%$ at depth~$6$, $1.8\%$ at depth~$8$, and $4.9\%$, $8.8\%$,
$13.7\%$ at depths $10$, $12$, $16$, concentrated on adult and
spambase. Detecting weakly relevant features in deep trees therefore
can require more draws. The exact relevance test for trees
remains polynomial even at unbounded depth.

\begin{table}[t]
\centering
{\small
\begin{tabular}{@{}lccc@{}}
\toprule
Features & 100 draws & 1{,}000 draws & 10{,}000 draws \\
\midrule
15 & 0.0070 & 0.0023 & 0.0007 \\
16 & 0.0062 & 0.0020 & 0.0006 \\
20 & 0.0048 & 0.0015 & 0.0005 \\
22 & 0.0048 & 0.0015 & 0.0005 \\
\bottomrule
\end{tabular}}
\caption{Mean absolute error of the Monte Carlo estimate of $2^{-(n-1)}\mathrm{PRI}$ over relevant features, pooled by feature count across available datasets.}
\label{tab:app-mc}
\end{table}

\paragraph{Stability and caveats.}
On the first four datasets, pooling model classes at each feature
count over the first five seeds gives reversal rates of $56\%$,
$63\%$, and $60\%$ at $16$, $20$, and $22$ features, respectively.
The sweeps select features by mutual information on the entire
dataset before the train/test split. These summaries describe
explanations for the fitted models. They do not estimate predictive
performance on independent data. The full-feature runs omit selection.
All explanations use the full binary cube, including assignments
that violate the original categorical encoding. Near ties can
affect rank correlations. We rank unrounded values in the sweeps and
round to twelve decimal places for the full-feature votes. We group trees by their training depth limit and
evaluate each bound at the depth reached.

\setcounter{theorem}{0}
\section{Product Background Distributions}\label{app:product-backgrounds}

We now replace the uniform background by a product distribution
with full support. Let $P$ be the law
of $Y\in\{-1,1\}^n$ with independent coordinates and
$p_j=P(Y_j=1)\in(0,1)$, let $\mu_j=2p_j-1$ and
$\sigma_j=2\sqrt{p_j(1-p_j)}$, and define
\[
\varphi_j(y)=\frac{y_j-\mu_j}{\sigma_j},
\qquad
\varphi_U=\prod_{j\in U}\varphi_j\quad(U\subseteq[n]).
\]
The functions $\varphi_U$ form an orthonormal basis of $L^2(P)$
\citep[Chapter~8]{odonnell2014}. Every
$g\colon\{-1,1\}^n\to\mathbb{R}$ expands as
$g=\sum_U\hat g_P(U)\varphi_U$ with $\hat g_P(U)=\mathbb{E}_P[g\,\varphi_U]$,
and $\varphi_U=\chi_U$ when $p_j=1/2$ for all $j$. For an
instance $x$ define the conditional prediction
$\nu_P(S)=\mathbb{E}_P[g(Y)\mid Y_S=x_S]$, the interventional SHAP
value $\SHAP_P(i)$ with the Shapley weights of
Section~\ref{sec:new-prelim-shap} applied to $\nu_P$, and the signed
coefficients $a^P_U=\hat g_P(U)\varphi_U(x)$. Independence ensures
that conditioning on $Y_S=x_S$ leaves the law of the other
coordinates unchanged, so this is the interventional value.

\begin{proposition}\label{prop:product-backgrounds}
Let $P$ be a product distribution with full support, $g$ a sign
function, and $x$ an instance. Then:
\begin{enumerate}
\item $\nu_P(S)=\sum_{U\subseteq S}a^P_U$ for every $S\subseteq[n]$,
  and $\sum_{U}a^P_U=g(x)$.
\item $T$ is a weak AXp for $x$ if and only if $\sum_{U\not\subseteq T}a^P_U=0$.
\item $\SHAP_P(i)=\sum_{U\ni i}a^P_U/|U|$.
\item Feature $i$ is irrelevant for $x$ if and only if
  \[
    \sum_{U\subseteq S} a^P_{U\cup\{i\}}=0
  \]
  for every $S\subseteq[n]\setminus\{i\}$ for which $S\cup\{i\}$ is a
  weak AXp. In particular, irrelevance implies $\sum_{U\ni i}a^P_U=0$.
\item Theorem~\ref{thm:gap} holds for $\SHAP_P$ when the signed mass
  at level $k$ is $\tau^P_{i,k}=\sum_{|U|=k,\,i\in U}a^P_U$.
\item If $g$ is computed by a decision tree of depth $d$, then
  $\hat g_P(U)=0$ whenever $|U|>d$.
\item $|\SHAP_P(i)|\leq 2\,P(Y_i\neq x_i)$.
\item For $n\geq2$, Theorem~\ref{thm:no-linear-relevance} extends to
  indices linear in $a^P_U$. In this range, no index that
  is linear in $g$, for fixed $x$, $i$, and $g(x)$, vanishes exactly for
  the irrelevant features. This includes interventional SHAP for
  any fixed background distribution, even a correlated one.
\end{enumerate}
\end{proposition}

\begin{proof}
For (1), independence gives
\[
\mathbb{E}_P[\varphi_U(Y)\mid Y_S=x_S]
=\varphi_{U\cap S}(x)\prod_{j\in U\setminus S}\mathbb{E}_P[\varphi_j(Y)].
\]
The product is zero unless $U\subseteq S$, in which case it is
the empty product. Expand $g$ and then take $S=[n]$ for the second
identity. For (2), full support gives every completion of $x_T$
positive conditional probability. Since $g$ is sign-valued, the
conditional mean equals $g(x)$ exactly when every completion has
that label. Apply (1) to $T$ and $[n]$.

For (3) and (4), let $S\subseteq[n]\setminus\{i\}$. By (1),
\[
\nu_P(S\cup\{i\})-\nu_P(S)=\sum_{U\subseteq S}a^P_{U\cup\{i\}}.
\]
In a uniform ordering, a fixed term $a^P_R$ with $i\in R$ enters
this sum for the predecessor set of $i$ precisely when $i$ is last
among the members of $R$, an event of probability $1/|R|$. This
proves (3). When $S\cup\{i\}$ is sufficient, (2) implies that the
difference vanishes exactly when $S$ is sufficient. This holds for
all such $S$ precisely when no minimal sufficient set contains $i$.
Taking $S=[n]\setminus\{i\}$ gives the last assertion of (4).
Now (5) follows by grouping (3) by level and applying the midpoint
argument of Appendix~\ref{app:proof-gap} to the zero sum in (4).

For (6), write the tree as a sum of leaf labels times path
indicators. Each indicator is a product of at most $d$ factors
$(1\pm y_j)/2$. Reduce repeated powers using $y_j^2=1$ and
substitute $y_j=\mu_j+\sigma_j\varphi_j(y)$. Only basis functions
of order at most $d$ occur.

For (7), fix $S\subseteq[n]\setminus\{i\}$ and set $q=P(Y_i\ne x_i)$.
Denote by $\nu^-$ the conditional
mean given $Y_S=x_S$ and $Y_i=-x_i$. Independence gives
\[
\nu_P(S\cup\{i\})-\nu_P(S)
=q\bigl(\nu_P(S\cup\{i\})-\nu^-\bigr).
\]
The difference in parentheses has magnitude at most $2$. Averaging
over predecessor sets proves the bound.

For (8), the four witnesses in Appendix~\ref{app:proof-impossibility}
have the same observed label and satisfy $g_\star=g_0-g_1+g_2$
pointwise. Their AXps are independent of the background. Any score
linear in $g$ at this fixed label preserves the identity, and so
cannot vanish on the first three witnesses alone. Each $a^P_U$ is
linear in $g$. For any fixed law $D$, the interventional value
$\mathbb E_{Y\sim D}[g(x_S,Y_{\bar S})]$ is also linear in $g$.
This last observation requires neither independence nor full support.
\end{proof}

\paragraph{Tree and majority-vote bounds.}
In Lemma~\ref{lem:decision-tree-marginal}, a weak AXp $A$ excludes
$i$, and $S$ fixes $s$ of its $a$ coordinates. Under the uniform law,
the remaining coordinates of $A$ match $x$ with probability
$2^{-(a-s)}$. Under $P$ this probability is
$\prod_{j\in A\setminus S}P(Y_j=x_j)$ under either conditioning on
$Y_i$. As the proof of item~(7) shows, the marginal also
carries the factor $P(Y_i\neq x_i)$ in place of $1/2$. Thus the argument behind
Theorems~\ref{thm:decision-tree-gap} and~\ref{thm:forest-severity}
depends on the coordinate biases. Item~(7) permits magnitudes above
$1$ when $P(Y_i\neq x_i)>1/2$.

\paragraph{Polynomial relevancy index.}
With $m$ coordinates free, the uniform law gives the grid
$1-j/2^{m-1}$ for the signed conditional prediction in
Section~\ref{sec:polynomial-spectral-indices}. Under $P$, the
attainable values can depend on which coordinates are free.
For each $m$, let $D_m$ be the finite set of possible signed
predictions $g(x)\nu_P(S)$ over all sign functions, instances and
sets $S$ with $n-|S|=m$. Replace $\Phi_m$ by
\[
\Phi_{m,P}(t)=\prod_{v\in D_m\setminus\{1\}}\frac{t-v}{1-v}.
\]
This equals $1$ at $1$ and $0$ at every other point of $D_m$.
By items~(2) and~(4), the resulting sum of squared marginals
vanishes exactly for irrelevant features. The uniform upper
bound of $1$ on each squared term need no longer hold. For example,
if $g(y)=y_i$, each marginal has magnitude $2P(Y_i\ne x_i)$.
For correlated backgrounds the product expansion in item~(1)
can fail, even though item~(8) still applies.

\paragraph{Empirical results.}
We clipped each training frequency of bit $1$ to $[0.02,0.98]$
and took $p_j$ to be its complement, since bit $1$ maps to sign
$-1$. In the main sweeps
on the first four datasets at $16$ and $20$ features (seeds $0$ to $4$),
the maximum $|\SHAP_P|$ over irrelevant features ranged from $0.54$
to $0.63$ across tree depth settings, compared with $0.25$ to $0.68$
under the uniform law. Across all sweeps, the largest values for
votes and the other models were $1.03$ and $1.02$, respectively.
Relevance is independent of the background. We computed these SHAP
values in floating point and report maxima without testing for exact
zeros.

\section*{Acknowledgments}
We acknowledge ERC SYMTRUST (101097056), DFG EXC
2092 CASA (390781972, Germany's Excellence Strategy),
ANID Millennium Science Initiative (ICN17002) and ANID
Doctorado Nacional 2025 (folio~21251617, M.~A.~Schild).

\bibliography{aaai2027}
\end{document}